%% file: main.tex
\documentclass[10pt,twocolumn,letterpaper]{article}

\usepackage[pagenumbers]{cvpr}
\input{preamble}

\definecolor{memorrust}{HTML}{B53B13} %
\definecolor{cvprblue}{rgb}{0.21,0.49,0.74}
\usepackage[pagebackref,breaklinks,colorlinks,allcolors=memorrust,citecolor=cvprblue]{hyperref}
\hypersetup{pdfauthor={},pdftitle={Memor: Scaling Flexible Memory Decoding for Spatial Intelligence}}
\def\confName{CVPR}
\def\confYear{2027}
\title{Memor: Scaling Flexible Memory Decoding for Spatial Intelligence}
\input{includes/authors}
\makeatletter
\apptocmd{\@maketitle}{\input{figures/teaser}}{}{\PackageError{memor}{Could not attach teaser}{}}
\makeatother
\begin{document}
\maketitle
\input{sec/0_abstract}
\input{sec/1_intro}
\input{sec/2_related}
\input{sec/3_memor}
\input{sec/4_scaling}

\input{sec/5_transfer}
\input{sec/6_conclusion}
\FloatBarrier
\label{sec:body-end}
\clearpage
\label{sec:back-matter-start}
  \input{sec/supplement_overview}
  \clearpage
  \begingroup\small
  \input{sec/contributions}
  \input{sec/acknowledgments}
\input{sec/7_llm_usage}
  \par\endgroup
  \clearpage
\input{references/supplement_citations}
{\small
\pdfbookmark[1]{References}{memor-references}%
\bibliography{main}
}
\end{document}

%% file: preamble.tex
\usepackage[T1]{fontenc}
\usepackage[utf8]{inputenc}
\ifdefined\DeclareUnicodeCharacter
  \DeclareUnicodeCharacter{03A9}{\ensuremath{\Omega}}
\else
  \usepackage{newunicodechar}
  \newunicodechar{Ω}{\ensuremath{\Omega}}
\fi
\usepackage{placeins}
\usepackage{flafter}
\usepackage{needspace}
\usepackage{pifont}
\usepackage{colortbl}
\usepackage{tikz}
\usepackage{microtype}
\pretocmd{\subsection}{\FloatBarrier\Needspace{4\baselineskip}}{}{\PackageError{memor}{Could not install subsection float barrier}{}}
\pretocmd{\section}{\Needspace{4\baselineskip}}{}{\PackageError{memor}{Could not install section space guard}{}}
\makeatletter
\renewcommand\paragraph{\@startsection{paragraph}{4}{\z@}{0.25\baselineskip minus 1.5pt}{-1em}{\normalfont\normalsize\bfseries}}
\makeatother
\input{includes/notation}

%% file: includes/notation.tex
\newcommand{\memor}{Memor\xspace}
\newcommand{\scenememory}{\mathcal{M}}

\DeclareRobustCommand{\cmark}{\ding{51}}
\DeclareRobustCommand{\xmark}{{\color{gray}\ding{55}}}
\DeclareRobustCommand{\pmark}{\tikz[baseline=-0.6ex]{\draw[line width=0.4pt] (0,0) circle (0.6ex); \fill (0,-0.6ex) arc (-90:90:0.6ex) -- cycle;}}
\newcommand{\memorhost}{facebookresearch.github.io/memor}
\newcommand{\memorurl}{https://\memorhost}
\newcommand{\suppbaseurl}{\memorurl/supplement}
\DeclareRobustCommand{\projectlink}[2]{%
  \href{\memorurl/index.html\##1}{#2}}
\makeatletter
\newcommand{\memor@defsupp}[3]{%
  \@namedef{memor@supp@slug@#1}{#2}%
  \@namedef{memor@supp@letter@#1}{#3}%
}
\memor@defsupp{Pretraining recipe}{pretraining-recipe}{A}
\memor@defsupp{Data overview}{data-overview}{B}
\memor@defsupp{Modeling ablations}{modeling-ablations}{C}
\memor@defsupp{Architecture comparisons}{architecture-comparisons}{D}
\memor@defsupp{Scaling studies}{scaling-studies}{E}
\memor@defsupp{Benchmark breakdowns}{benchmark-breakdowns}{F}
\memor@defsupp{Online memory}{online-memory}{G}
\memor@defsupp{Learned world frame}{learned-world-frame}{H}
\memor@defsupp{4D tracking}{tracking}{I}
\memor@defsupp{3D language grounding}{language-grounding}{J}
\memor@defsupp{Robot navigation}{robot-navigation}{K}
\memor@defsupp{View synthesis}{view-synthesis}{L}
\memor@defsupp{Limitations}{limitations}{M}
\memor@defsupp{Extended related work}{extended-related-work}{N}
\DeclareRobustCommand{\suppref}[2][]{%
  \ifcsname memor@supp@slug@#2\endcsname
    \edef\memor@slug{\csname memor@supp@slug@#2\endcsname}%
      \if\relax\detokenize{#1}\relax
        \href{\suppbaseurl/\memor@slug.html}{Supplement, \emph{#2}}%
      \else
        \href{\suppbaseurl/\memor@slug.html\##1}{Supplement, \emph{#2}}%
      \fi
  \else
    Supplement, \emph{#2}%
  \fi
}
\DeclareRobustCommand{\supppagelink}[2]{%
    \href{\suppbaseurl/#1}{\textbf{#2}}%
}
\makeatother
\definecolor{rankfirst}{HTML}{FACF94}
\definecolor{ranksecond}{HTML}{FDEEDA}
\newcommand{\dashedrulewidth}{\linewidth}
\newcommand{\dashedmidrule}{\noalign{\vskip\aboverulesep\hbox to \dashedrulewidth{\color{black!45}\leaders\hbox to 3pt{\hss\vrule height \lightrulewidth width 1.6pt\hss}\hfill}\vskip\belowrulesep}}
\newsavebox{\fittabularbox}
\newcommand{\fittabular}[3]{\begingroup
  \setlength{\tabcolsep}{0pt}\renewcommand{\dashedrulewidth}{0pt}%
  \sbox{\fittabularbox}{\begin{tabular}{@{}#2}#3\end{tabular}}%
  \setlength{\tabcolsep}{\dimexpr(\columnwidth-\wd\fittabularbox)/\numexpr2*#1-1\relax\relax}%
  \ifdim\tabcolsep<1pt\PackageWarning{memor}{fittabular: columns need \the\wd\fittabularbox\space of \the\columnwidth; the gaps are \the\tabcolsep}\fi%
  \renewcommand{\dashedrulewidth}{\columnwidth}%
  \begin{tabular}{@{}#2}#3\end{tabular}%
  \endgroup}
\DeclareRobustCommand{\refval}[1]{{\color{black!50}#1}}
\DeclareRobustCommand{\nodata}{{\color{black!35}--}}
\DeclareRobustCommand{\rankkey}[2]{{\setlength{\fboxsep}{1pt}\colorbox{#1}{\strut #2}}}

%% file: includes/authors.tex
\newcommand{\memorname}[3]{\mbox{\href{#2}{\textcolor{black}{#1}}\textsuperscript{#3}}}
\newcommand{\namesep}{\quad}
\makeatletter
\patchcmd{\@maketitle}{\vspace*{24pt}}{\vspace*{8pt}}{}%
  {\PackageError{memor}{Could not adjust the preprint title gap}{Check the CVPR title block.}}
\makeatother
\newcommand{\namerow}{\\[2pt]}
\newcommand{\memorbyline}{%
  \memorname{Nikhil Keetha}{https://nik-v9.github.io/}{1, 2\,\textasteriskcentered}\namesep
  \memorname{Yuchen Zhang}{https://infinity1096.github.io/}{1, 2\,\textasteriskcentered}\namesep
  \memorname{Johannes Schönberger}{https://demuc.de/}{1\,\textdagger}\namesep
  \memorname{Duncan Zauss}{https://www.linkedin.com/in/duncan-zauss/}{1\,\textdagger}\namesep
  \memorname{Manuel Lopez-Antequera}{https://m.lopezantequera.com/}{1\,\textdagger}\namerow
  \memorname{Mehar Khurana}{https://meharkhurana03.github.io/}{2\,\textdaggerdbl}\namesep
  \memorname{Darshil Jariwala}{https://www.linkedin.com/in/darshil-jariwala/}{2\,\textdaggerdbl}\namesep
  \memorname{Minsik Jeon}{https://msjeon.me/}{2\,\textdaggerdbl}\namesep
  \memorname{Saksham Sharma}{https://thelowesttype.github.io/}{2\,\textdaggerdbl}\namesep
  \memorname{Jay Karhade}{https://jaykarhade.github.io/}{2\,\textdaggerdbl}\namesep
  \memorname{Omar Alama}{https://oasisartisan.github.io/}{2\,\textdaggerdbl}\namerow
  \memorname{Lorenzo Bertoni}{https://scholar.google.com/citations?user=f-4YHeMAAAAJ}{1\,\textdaggerdbl}\namesep
  \memorname{Linfei Pan}{https://lpanaf.github.io/}{1\,\textdaggerdbl}\namesep
  \memorname{Kevin Sheridan}{https://www.linkedin.com/in/kevin-sheridan-7552b9106/}{1\,\textdaggerdbl}\namesep
  \memorname{Khiem Vuong}{https://kvuong2711.github.io/}{1, 2\,\textdaggerdbl}\namesep
  \memorname{Jensen Zhou}{https://jensenzhou.com/research/}{1\,\textdaggerdbl}\namerow
  \memorname{Christian Richardt}{https://richardt.name/}{1\,\textsection}\namesep
  \memorname{Peter Hedman}{https://phogzone.com/}{1\,\textsection}\namesep
  \memorname{Samuel Rota Bulò}{https://scholar.google.com/citations?user=484sccEAAAAJ}{1\,\textsection}\namesep
  \memorname{Shubham Tulsiani}{https://shubhtuls.github.io/}{2\,\textsection}\namerow
  \memorname{Sebastian Scherer}{https://theairlab.org/team/sebastian/}{2\,\textsection}\namesep
  \memorname{Wenshan Wang}{https://theairlab.org/team/wenshan/}{2\,\textsection}\namesep
  \memorname{Deva Ramanan}{https://www.cs.cmu.edu/~deva/}{2\,\textsection}\namesep
  \memorname{Peter Kontschieder}{https://scholar.google.com/citations?user=CxbDDRMAAAAJ}{1\,\textsection}%
}
\hypersetup{pdfauthor={\memorbyline}}
\newcommand{\memorauthorblock}{%
  \begin{minipage}{\dimexpr\textwidth-2\tabcolsep\relax}
    \centering\normalsize
    \memorbyline\par\medskip
    \textsuperscript{1}Meta\qquad\textsuperscript{2}Carnegie Mellon University\par\medskip
    {\small
      \textsuperscript{\textasteriskcentered}Co-Leads\quad
      \textsuperscript{\textdagger}Core Training, Benchmarking \& Data Infra\quad
      \textsuperscript{\textdaggerdbl}Core Post-Training\quad
      \textsuperscript{\textsection}Advising \& Funding\par}
  \end{minipage}%
}
\author{\memorauthorblock}

%% file: figures/teaser.tex
\begin{minipage}{\textwidth}
\captionsetup{hypcap=false}
\centering
\newsavebox{\teaserart}
\sbox{\teaserart}{\includegraphics[width=\linewidth,height=63.5mm,keepaspectratio]{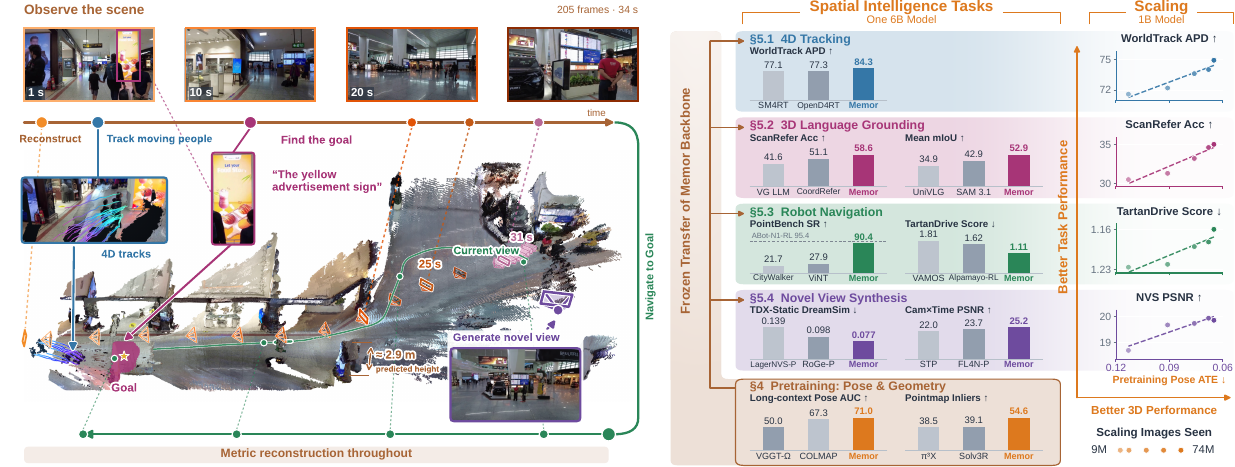}}%
\newcommand{\teaserlink}[5]{%
  \rlap{\hspace{#1\wd\teaserart}\raisebox{#2\ht\teaserart}[0pt][0pt]{%
    \hyperref[#5]{\phantom{\rule{#3\wd\teaserart}{#4\ht\teaserart}}}}}}%
\leavevmode
\teaserlink{.574}{.867}{.166}{.081}{sec:tracking}%
\teaserlink{.574}{.682}{.181}{.081}{sec:grounding}%
\teaserlink{.574}{.497}{.173}{.081}{sec:navigation}%
\teaserlink{.574}{.312}{.180}{.081}{sec:view-synthesis}%
\teaserlink{.574}{.122}{.196}{.086}{sec:scaling}%
\teaserlink{.013}{.417}{.133}{.211}{sec:tracking}%
\teaserlink{.036}{.180}{.027}{.235}{sec:tracking}%
\teaserlink{.065}{.658}{.115}{.084}{sec:tracking}%
\usebox{\teaserart}
\captionof{figure}{\textbf{Pretrained only for pose and geometry, \memor encodes images into one memory and reads it out for 3D reconstruction, 4D tracking, 3D language grounding, robot navigation, and novel view synthesis, and every task improves as pretraining scales.}
Left: from the same memory of an airport walk, \memor recovers the \textbf{\textcolor[HTML]{A76435}{metric reconstruction}} and \textbf{\textcolor[HTML]{F28C28}{camera trajectory}} (shaded by time), \hyperref[sec:tracking]{\textbf{\textcolor[HTML]{3577A7}{tracks people in 4D}}}, locates a \textbf{\textcolor[HTML]{A73577}{sign in 3D}} from a \textbf{\textcolor[HTML]{A73577}{language query}}, plans a \textbf{\textcolor[HTML]{2A8658}{path}} from the \textbf{\textcolor[HTML]{B76896}{latest views}} to the sign (star), and \textbf{\textcolor[HTML]{6E4B9E}{synthesizes a novel view}}.
Middle: one \memor 6B model outperforms state-of-the-art reconstruction methods and task-specific baselines.
We compare long-context pose AUC (equal mean over B1--B3, \cref{tab:long-context}), TDX pointmap inliers (\cref{tab:tdx}), tracking on moving points (\cref{tab:tracking}), image-only grounding on ScanRefer and OVSS (\cref{tab:grounding}), and navigation without RL on PointBench and TartanDrive (\cref{tab:navigation}).
For view synthesis, we report TDX-Static-14 DreamSim (\cref{tab:view-synthesis}) and Cam$\times$Time PSNR (\cref{tab:dynamic-view-synthesis}); \mbox{-P} marks baselines given ground-truth input poses, unlike \memor.
Right: across five 1B checkpoints (9M to 74M images), at a fixed decoder budget, all four tasks improve as pose error falls.}
\label{fig:teaser}
\end{minipage}\par\medskip

%% file: sec/0_abstract.tex
\begin{abstract}
\pdfbookmark[1]{Abstract}{memor-abstract}%
Models for spatial intelligence are largely built per task, yet they share one computation: they encode images into a latent scene memory and read it out.
Since many of these tasks depend on camera motion and metric 3D structure, we ask: can pose and geometry pretraining alone produce one memory that serves them all?
We answer with \memor, in which any task can read the same memory with its own queries, ranging from 3D points and camera rays to language and noisy tokens for generation.
The same weights build the memory offline over all views or online as views arrive.
\par\newpage\noindent\ignorespaces
\memor keeps improving with model and data scale: at 6B parameters it is the most accurate feed-forward reconstruction model offline and online and, without bundle adjustment, matches or outperforms SfM on up to 2,048 views.
We freeze the backbone and train only the task decoders, using a small fraction of the pretraining GPU-hours.
They rival or outperform specialized methods in 4D tracking, 3D language grounding, robot navigation, and static plus dynamic novel view synthesis.
All four tasks improve as the backbone sees more images during pretraining.
We will release the model, benchmarks, and training recipe.
Project~page:~\href{\memorurl/index.html}{\mbox{\memorhost}}.
\renewcommand{\endabstract}{\par\vspace{-5pt}}%
\end{abstract}

%% file: sec/1_intro.tex
\section{Introduction}
\label{sec:intro}

Spatial intelligence is the ability to perceive, understand, and reason about the geometric and semantic structure of the physical world from multimodal sensory input, anchored primarily in visual perception.
It underlies a broad range of capabilities, such as recovering camera motion and dense 3D structure, tracking how a scene moves over time, grounding language in 3D, enabling robot embodiment, and synthesizing novel views.
Today, each capability largely has its own model (\cref{tab:capabilities}): a task-specific specialist~\cite{JeonKRT2026,SingeKRKL2026, WilliDGRT2016,WilliWGDRBT2017,TriesSFWS2026}, a generalist trained across a task family~\cite{KeethMSPZFKZWALLRRRSK2026,CarioGHDHSRAKHLMGKMGWSRAMXWZMHDVPLLKCDRSZF2026}, or a vision-language or vision-language-action model (VLM or VLA) adapted to it~\cite{ZhengHW2025,JainSWAMSMF2025,GongGHKLLLLLLLMSTWYGGGLPYYGGHJPSYZCHMSYZCMSTZCWTX2026,HirosGSL2026,CastrRGSBZSTRMBG2026,NVIDIWLBCCCCDDDFHHKLLLLLLLLMMPPRSSSTTWWXYYYZZIP2025}.

\input{tables/capabilities}

At their core, these models share one computation.
They encode multi-view images or a video into a latent representation of the scene, which we call \emph{memory}, and read this memory out for a specific task.
Offline settings can build this memory bidirectionally over all views, whereas streaming settings such as robotics must update it online.

Where these models differ most is in how their memory is pretrained.
Video models learn it from self-supervised or generative objectives: D4RT~\cite{ZhangLKRMXSSBHGZZS2026} initializes its encoder from VideoMAE~V2~\cite{WangHZTHWWQ2023}, while GenCeption~\cite{WangZKUWZCHABZS2026} and Gen4P~\cite{XiaJZ2026} repurpose video generators as perceivers.
VLMs and VLAs inherit theirs from vision-language pretraining on images and text, and segmentation models such as SAM from large-scale 2D masks~\cite{KirilMRMRGXWBLDG2023,RaviGHHRMKRRGMPACWGDF2025,CarioGHDHSRAKHLMGKMGWSRAMXWZMHDVPLLKCDRSZF2026}.
Yet the capabilities above depend on knowing how the camera moves and how the scene is laid out in metric 3D, which none of these 2D objectives supervise directly.
Visual geometry transformers do: they pretrain on pose and geometry, building memory over image sets~\cite{WangLCCR2024,WangCKVRN2025,KeethMSPZFKZWALLRRRSK2026,CabonSACCRL2025,WangZZCZLCPSH2025,LinCLCLZPGZSFK2026} or over streams in the online setting~\cite{WangZHEK2025,WangA2025,ChenGZCXWRCZSYX2026,ChengTYDCDGYRZCW2026,WangA2026,WangA2026a}.

Geometry has therefore become a popular add-on: recent VLMs and VLAs fuse, align, or distill geometry-transformer features to improve spatial reasoning and control~\cite{AbouzMSSS2025,LiSZWDWZL2026,ZengQCXXWLXW2026,ZhangZLKF2026,ZhengHLW2025}, and VGGT-$\Omega$~\cite{WangCZKSLBNVR2026} shows that reconstruction itself keeps improving with data and model scale.
In both cases, geometry serves another model or the reconstruction task.
We ask a broader question: ``\textbf{Can pose and geometry pretraining alone produce one memory that serves every spatial intelligence capability?}''
This requires a memory that any task can query, that can be built offline and online, and that improves with scale across tasks.

Existing geometry models fall short on all three requirements.
First, their readout is narrow: visual geometry transformers, including the scaled-up VGGT-$\Omega$, decode one output per input view, and existing memory-based decoders~\cite{SajjaMPBGRVLDDUFT2022,ZhangLKRMXSSBHGZZS2026,XiaJZ2026,JeonKRT2026} support only a few query types, such as pixels, 3D points, or rays, rather than one interface through which any task can query the memory~\cite{JaeglBADIDKZBSHBZVC2022}.
Second, offline and online memory encoding mostly live in separate models: streaming variants are typically fine-tuned or distilled from offline models~\cite{WangZHEK2025,WangA2025,WuZZL2025,LanLHZCLDYLP2026,ZhuoZGWZL2025,ChengTYDCDGYRZCW2026}, giving up bidirectional processing and, with it, one performant representation for both settings.
Online, they either keep key-value caches that grow with every frame and layer~\cite{LanLHZCLDYLP2026,ZhuoZGWZL2025} or compress the scene into a fixed-size state~\cite{WangZHEK2025,ChenCXGC2026} whose accuracy degrades on long sequences~\cite{ChenCXGC2026,ChenGZCXWRCZSYX2026,ChengTYDCDGYRZCW2026}.
Third, the strongest geometry models scale frame-wise architectures~\cite{WangCZKSLBNVR2026,KeethMSPZFKZWALLRRRSK2026,WangZZCZLCPSH2025,LinCLCLZPGZSFK2026}, which train on fewer images per GPU-hour than memory-based decoding (\cref{sec:pretraining,sec:architecture-comparison,sec:training-scale}) and thus see less data under a fixed compute budget.

We answer this question with \memor (\cref{fig:teaser}), a foundation model for spatial intelligence in which flexible memory encoding and decoding, scaled with pose and geometry pretraining, yield one representation that transfers to a wide palette of tasks.
Our contributions:
\begin{enumerate}
\item \textbf{Flexible memory decoding}, where every task reads one shared memory through the same interface, with queries such as patches, 3D points, camera rays, language, learnable embeddings, or noisy tokens for generative planning and view synthesis.
\item \textbf{Flexible memory encoding}, where the same model builds memory bidirectionally over all views or causally in rolling chunks, and outperforms state-of-the-art models trained for either mode alone.
Coupled with flexible decoding, the growing memory also lets \memor revisit earlier predictions.
\item \textbf{Pose and geometry as the scaling substrate}, where \memor matches the strongest architectures at equal compute under one recipe while training on 20--34\% more images per GPU-hour, and keeps improving with model and data scale (\cref{sec:pretraining,sec:architecture-comparison,sec:training-scale}).
\memor's frozen memory transfers to 4D tracking, 3D language grounding, navigation, and static plus dynamic novel view synthesis, and all four gain with pretraining scale (\cref{fig:teaser}, \cref{sec:transfer}).
For each task, we freeze the 6B backbone and train only the decoder, using about 5\% or less of the GPU-hours spent on pretraining.
\item \textbf{An open, state-of-the-art foundation model for spatial intelligence}, pretrained for pose and geometry on 2.4T tokens from 8M scenes, rivaling or outperforming specialists and generalists from all three pretraining families in \cref{tab:capabilities} (\cref{fig:teaser}, \cref{sec:scaling,sec:transfer}).
Its training contexts of up to 1M tokens are on par with those of frontier language models~\cite{DeepS2026}.
We will release the model, the benchmark suite, and the training recipe.
\end{enumerate}

%% file: tables/capabilities.tex
\begin{table}[!t]
\centering
\caption{\textbf{\memor serves pose \& geometry, 4D tracking, 3D grounding, embodiment, and novel view synthesis from one frozen memory, whereas existing models each serve only a subset.}
Scene memory is built offline over all views or online from a stream, and ``Frozen'' means downstream tasks read it without fine-tuning.
\cmark{}~reported by the cited work; \pmark{}~partial: 2D-only grounding, 4D~point forecasting rather than tracking, geometry backbone fine-tuned for view synthesis, or frozen features fed only to a VLA.}
\label{tab:capabilities}
\scriptsize
\renewcommand{\arraystretch}{1.12}
\fittabular{9}{l*{8}{c}}{%
\toprule
& \multicolumn{5}{c}{\makebox[0pt]{Capabilities}} & \multicolumn{3}{c}{\makebox[0pt]{Scene memory}} \\
\cmidrule(lr){2-6}\cmidrule(lr){7-9}
Model & Geo. & 4D & Grnd. & Emb. & NVS & Off. & On. & Frozen \\
\midrule
\multicolumn{9}{@{}l}{\textit{Video and 2D pretraining}} \\
SAM~3~\cite{CarioGHDHSRAKHLMGKMGWSRAMXWZMHDVPLLKCDRSZF2026} & \xmark & \xmark & \pmark & \xmark & \xmark & \cmark & \cmark & \xmark \\
GenCeption~\cite{WangZKUWZCHABZS2026} & \cmark & \xmark & \pmark & \xmark & \xmark & \cmark & \xmark & \xmark \\
\dashedmidrule
\multicolumn{9}{@{}l}{\textit{Vision-language pretraining}} \\
3D VLMs~\cite{ZhengHW2025,WangZWFZZ2025,LinJLF2026,JainSWAMSMF2025} & \xmark & \xmark & \cmark & \xmark & \xmark & \cmark & \xmark & \xmark \\
VLAs~\cite{GongGHKLLLLLLLMSTWYGGGLPYYGGHJPSYZCHMSYZCMSTZCWTX2026,HirosGSL2026,CastrRGSBZSTRMBG2026,NVIDIWLBCCCCDDDFHHKLLLLLLLLMMPPRSSSTTWWXYYYZZIP2025,LiXGLYXZCSWMCYLW2026,ZhouZYLZBCCLTWYZLLB2026,ChouWHHYFWLKZBLSBZYFKY2026} & \xmark & \pmark & \pmark & \cmark & \xmark & \cmark & \xmark & \xmark \\
\dashedmidrule
\multicolumn{9}{@{}l}{\textit{Pose and geometry pretraining}} \\
LingBot-Map~\cite{ChenGZCXWRCZSYX2026} & \cmark & \xmark & \xmark & \xmark & \xmark & \xmark & \cmark & \xmark \\
MUSt3R~\cite{CabonSACCRL2025} & \cmark & \xmark & \xmark & \xmark & \xmark & \cmark & \cmark & \xmark \\
VGGT-$\Omega$~\cite{WangCZKSLBNVR2026} & \cmark & \xmark & \xmark & \pmark & \xmark & \cmark & \xmark & \pmark \\
NVS models~\cite{SzymaCWRV2026,HongYASKSKKKHK2026,LangKHW2026} & \pmark & \xmark & \xmark & \xmark & \cmark & \cmark & \xmark & \xmark \\
D4RT~\cite{ZhangLKRMXSSBHGZZS2026} & \cmark & \cmark & \xmark & \xmark & \xmark & \cmark & \xmark & \xmark \\
\textbf{\memor} & \cmark & \cmark & \cmark & \cmark & \cmark & \cmark & \cmark & \cmark \\
\bottomrule
}
\end{table}

%% file: sec/2_related.tex
\section{Related Work}
\label{sec:related}

\paragraph{Memory decoding.}
Query decoding lets one representation serve outputs of varying size and meaning.
Perceiver IO~\cite{JaeglBADIDKZBSHBZVC2022} showed this on language, optical flow, and games, reading all outputs from a fixed-size latent.
In 3D, SRT~\cite{SajjaMPBGRVLDDUFT2022} renders novel views and semantics by querying a set-latent scene representation with rays, and recent feed-forward and generative view-synthesis models scale ray-queried decoding~\cite{JinJTZBZLSX2025,SzymaCWRV2026,HongYASKSKKKHK2026} or condition video diffusion on geometric features~\cite{LangKHW2026,CelenJHTP2026,HuangJCGWLH2026}, but train or fine-tune their backbones for rendering alone.
Geometry models read out more narrowly: frame-wise transformers~\cite{WangCKVRN2025,WangZZCZLCPSH2025,KeethMSPZFKZWALLRRRSK2026,LinCLCLZPGZSFK2026,WangCZKSLBNVR2026} decode one output per input view, and memory-based 4D decoders~\cite{ZhangLKRMXSSBHGZZS2026,XiaJZ2026,LuoZLPL2026} query a video latent for geometry and motion at chosen pixels and times.
\memor can read any query type from one memory that grows with the scene, independently or as a set (\cref{sec:decoding}).

\paragraph{Memory encoding.}
Streaming reconstruction models carry a recurrent state~\cite{WangZHEK2025,ChenCXGC2026}, an explicit spatial memory~\cite{WangA2025,WuZZL2025,ChenQYLZ2025}, or the key-value cache of a causal transformer~\cite{ZhuoZGWZL2025,LanLHZCLDYLP2026,LiZWGCZZCSH2026}, which recent work bounds in size~\cite{MahdiAJTJ2025,YuanYYZZZZ2026,LuCHJCC2026} or extends with hybrid and long-horizon memory~\cite{ZhangHHSYCDS2026,ChenGZCXWRCZSYX2026,ChengTYDCDGYRZCW2026}.
Most are built for streaming alone, often by fine-tuning or distilling an offline model.
In concurrent work, Solv3R~\cite{KwakTKOY2026} serves offline, incremental, and streaming reconstruction with one looped transformer that keeps refining its multi-view solution.
\memor builds its memory bidirectionally or causally with the same weights, so one model and one set of decoders serve both settings.
Its rolling causal mode reads the final memory of all earlier chunks, which grows with the scene, whereas language models pass higher-layer memory forward one token at a time~\cite{FanLGJS2020} or as a few memory tokens per segment~\cite{BulatKB2022} (\cref{sec:memory}).

\paragraph{Geometric pretraining.}
Geometry models have grown from pairwise pointmaps~\cite{WangLCCR2024,LeroyCR2024} and correspondence~\cite{ZhangKLJCQKJHRSW2025,EdsteNZBALHKWF2026,NordsEBAHLWFK2026,LindeSMP2026} to multi-view transformers trained on large pose and geometry corpora~\cite{WangCKVRN2025,YangSLHTCCMF2025,WangZZCZLCPSH2025,KeethMSPZFKZWALLRRRSK2026,LinCLCLZPGZSFK2026,BurziFEZLRHHPLGT2026} and to dynamic scenes~\cite{ZhangHHJDCSY2025,KarhaKZGSSR2026,ZhangLKRMXSSBHGZZS2026,JeonKRT2026}, and VGGT-$\Omega$~\cite{WangCZKSLBNVR2026} scales a frame-wise transformer in data and model size.
Other methods reduce the need for pose and geometry labels through view synthesis~\cite{JiangTWJZBZLSHP2025,PrestBSO2026}, 3D reconstruction~\cite{ZhaoTWBZSTJ2026}, masked modeling or self-distillation~\cite{NordsEKB2026,NordsLLFBK2026}, or flow from unlabeled video~\cite{CongZJT2026}.
With these labels available at scale from synthetic, multi-sensor, and crowdsourced data, we pretrain \memor for pose and geometry on up to 1,024 views and reuse its frozen memory beyond reconstruction (\cref{sec:transfer}).

\paragraph{Foundation models for spatial intelligence.}
Several recent works propose a general substrate for visual intelligence: image and video generators repurposed as generalist perceivers~\cite{WangZKUWZCHABZS2026,XiaJZ2026,GabeuLPVSBTWZBGKBLGYGCWXZHFAS2026}, self-supervised video world models~\cite{AssraBFGHKMRRSZAGMHDBKLMSKLMCMLRB2025}, and VLMs scaled on spatial data~\cite{YangYHBYYTZXWLFLFX2026,CaiWGPXWYYWZSPLQLSDHCFDLPLLWLY2026}.
Yet none of them pretrains on ego-motion and dynamic metric 3D structure, a substrate that many spatial capabilities build on.
3D VLMs~\cite{ZhengHW2025,WangZWFZZ2025,LinJLF2026,JainSWAMSMF2025,ZhangLTWL2026} and VLAs~\cite{GongGHKLLLLLLLMSTWYGGGLPYYGGHJPSYZCHMSYZCMSTZCWTX2026,HirosGSL2026,CastrRGSBZSTRMBG2026,NVIDIWLBCCCCDDDFHHKLLLLLLLLMMPPRSSSTTWWXYYYZZIP2025} each serve part of spatial intelligence and increasingly borrow features from geometry models~\cite{ZhengHLW2025,LiSZWDWZL2026,ZengQCXXWLXW2026,ZhangZLKF2026} (\cref{tab:capabilities}).
\memor tests whether pose and geometry pretraining alone can provide that substrate: one memory, built offline or online, and read by a separate decoder for each task.

%% file: sec/3_memor.tex
\section{Memor: Flexible Memory and Decoding}
\label{sec:memor}
\memor builds one memory from a set of input images and answers every task by reading that memory out with queries (\cref{fig:decoding}).
Given $N$ views $\{I_n\}_{n=1}^{N}$, an image encoder $E$ tokenizes each view into image tokens ${X_n = E(I_n)}$, and a memory transformer $W$ consolidates the tokens of all views into the memory ${\scenememory = W(X_1, \dots, X_N)}$.
Together, $E$ and $W$ form the memory backbone, pretrained once (\cref{sec:scaling}) and frozen for all downstream tasks (\cref{sec:transfer}).

\subsection{Flexible memory decoding}
\label{sec:decoding}
\input{figures/decoding}
In \memor, every task reads the memory through one interface: a cross-attention decoder $D$ lets queries $Q$ attend to $\scenememory$, and a task head $h$ maps the readout to outputs, ${y = h(D(Q, \scenememory))}$.
Because the memory is shared, a new task needs only a new query type and a decoder much lighter than the backbone.
A query can be any token, such as an image patch, a 3D point, a camera ray, a phrase, a learnable embedding, or a noisy token for generation.
Task-specific conditions, such as the target camera frame or the noise level for generation, enter the queries, so the interface stays fixed.

Queries read the memory either independently or as a set (\cref{fig:decoding}).
Read independently, no query sees the others, so a task reads only what it needs, from a few points to a dense map.
As a set, the queries also attend to one another and are read out jointly, for example to predict a pose or a trajectory.

\subsection{Flexible memory encoding}
\label{sec:memory}
\input{figures/memory}
\memor's memory transformer stacks $L$ blocks, each applying frame-wise attention within every view, then global attention across views.
Offline, global attention is bidirectional over all views; online, chunks $C_1, \dots, C_T$ each attend to their own views and the memory built from earlier chunks (\cref{fig:memory}).
The memory grows as ${\scenememory_t = [\scenememory_{t-1};\, W(X_{C_t} \mid \scenememory_{t-1})]}$.
We train one model for both modes and for varying chunk sizes via readout forcing (\cref{sec:training-scale}), so the same weights can reconstruct an entire collection at once or follow a stream as it arrives.
Decoders can read $\scenememory_t$ after any chunk, so earlier predictions can be revised as new views arrive (\cref{sec:reconstruction}).

Block-causal transformers~\cite{ZhuoZGWZL2025,LanLHZCLDYLP2026} condition each layer on same-layer history, requiring key-value caches at all $L$ global attention layers.
Our rolling causal mode instead lets every layer project its own keys and values from the final-layer memory $\scenememory_{t-1}$, stored once.
Each chunk's final memory is available when the next arrives, so reading it adds only layer-specific projections.
The final-layer memory provides stronger conditioning than intermediate features~\cite{FanLGJS2020}.

For long contexts, \memor uses sparse attention~\cite{LuJLDJHLHYWHYXXLCZYSWZYZZQ2025}, which can revisit the same memory regions.
Caching these regions' layer-specific keys and values keeps inference fast without per-layer caches (\suppref[rs-cache-title]{Online memory}).

LastKV~\cite{cai2026lastkv} advocates sharing historical keys and values across layers, whereas our reconstruction ablations favor layer-specific over shared projections.

With one view per chunk, rolling causal encoding raises pose AUC@5 over an identically trained block-causal transformer by 2.6 points averaged over \mbox{2--128} views and by 4.5 at 128 views.
Sequential chunk dependencies slow training relative to parallel block-causal transformers.
However, vision tasks provide many tokens per chunk and thus reasonable parallelism, limiting the slowdown to at most $2\times$ (\suppref[rs-training-title]{Online memory}).
\FloatBarrier

%% file: figures/decoding.tex
\begin{figure}[!htbp]
\centering
\includegraphics[width=\linewidth]{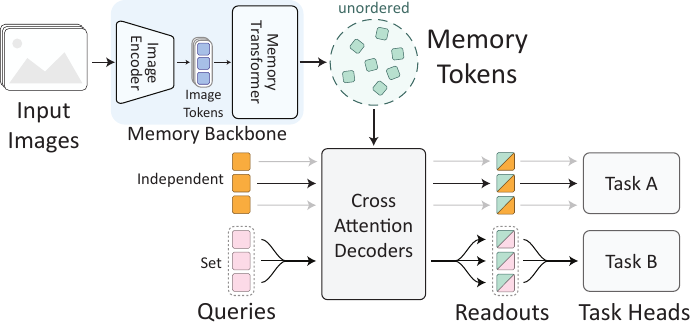}
\caption{\textbf{In \memor, all tasks share one memory and differ only in how they query it.}
The memory backbone consolidates the images into memory tokens.
For each task, a four-layer cross-attention decoder reads the shared memory with task-specific queries, and a head maps the readouts to outputs.
Queries read the memory either independently (top) or as a mutually attending set (bottom).}
\label{fig:decoding}
\end{figure}

%% file: figures/memory.tex
\begin{figure}[!htbp]
\centering
\includegraphics[width=\linewidth]{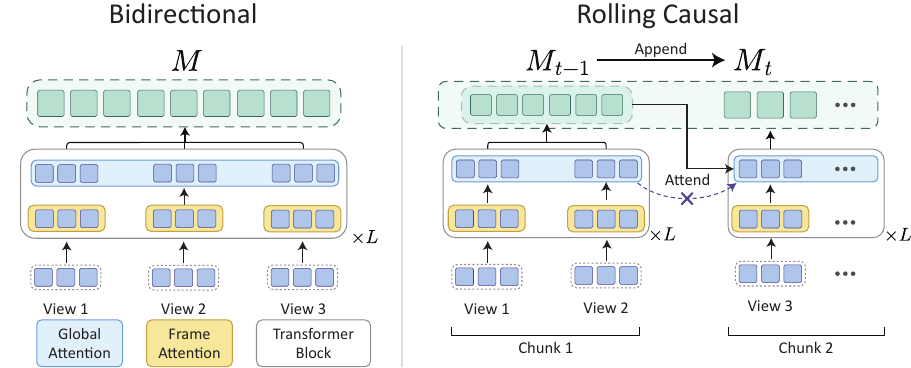}
\caption{\textbf{The same memory transformer in \memor can build memory either offline or online.}
Each of the $L$ blocks applies frame-wise attention within every view, then global attention across views.
Bidirectional (left): all views form one chunk and attend to one another, producing the memory $\scenememory$.
Rolling causal (right): views arrive in chunks, and the global attention of every block reads earlier chunks only through their final memory $\scenememory_{t-1}$, not through per-layer caches as in block-causal attention.
After all $L$ blocks, the chunk's final-layer tokens are appended to form $\scenememory_t$.}
\label{fig:memory}
\end{figure}

%% file: sec/4_scaling.tex
\section{Scaling Memor}
\label{sec:scaling}
Scaling a foundation model starts with a benchmark to measure it, data to train it, and a scalable objective (\cref{sec:pretraining}).
With these in place, we test \memor's architecture and scaling under controlled budgets (\cref{sec:architecture-comparison,sec:training-scale}) and show that the scaled-up model achieves state-of-the-art offline and online reconstruction (\cref{sec:reconstruction}).

\paragraph{TDX benchmark.}
\label{sec:benchmark}
We measure progress on TDX, a multi-view benchmark of nearly 200K samples, to be released.
It spans 23 indoor and outdoor datasets~\cite{SchoepSGSSPG2017,YeshwLND2023,WangZWHQWHKS2020,ZhouTFFS2018,BlumMOEDPB2025,LingSTZXWYGYLLSAMKKHZBB2024,JenseDVTA2014,BurriNGSROAS2016,GeigeLSU2013,SarliDSSGLMP2022,ZhouWZCGLMLWZLLYFCSPZH2026,JooLTGNMKNS2015,ShottGZICF2013,DuckwHRZTLSB2024,BarroMVSH2023,PatelYQCSHW2025,BriziGDFSDG2024,GaoLTRK2022,AzinoMGNT2022,ButleWSB2012,SturmEEBC2012}, including most used to evaluate prior feed-forward models, with static and dynamic scenes from unordered images, videos, or multi-camera rigs.

For each scene and view count from 2 to 128, TDX fixes input sets that favor traversal (T) along long view chains, density (D) within a region, or extent (X) across the scene, each ordered by covisibility or as a loop.
It scores pose, rays, depth, pointmaps, and metric scale (\mbox{\suppref[bb-tdx]{Benchmark breakdowns}}).

\paragraph{Long-context benchmark.}
Our Long-context Benchmark, spanning 27 datasets (the above 23 and the 4 varying-overlap SMERF~\cite{DuckwHRZTLSB2024,BarroMVSH2023} datasets from MP-SfM~\cite{PatakSSP2025}), evaluates long scenes in three bands of up to 512, 1,024, and 2,048 views (\mbox{B1--B3}), using a whole scene if it fits the band and otherwise subsampling it by pruning its view graph.

\paragraph{Training data.}
We pretrain on internal metric data: over 365M unique images from 8M synthetic and real, indoor and outdoor, static and dynamic scenes, captured with setups ranging from free virtual cameras to vehicle and robot rigs, with views sampled by covisibility (\mbox{\suppref[do-composition]{Data overview}}).

No scene from any benchmark in this paper is used in pretraining or in training any task decoder.

\subsection{Metric pose and geometry decoding}
\label{sec:pretraining}
\input{figures/pose_depth}
We chose \memor's decoders by controlled ablations at a fixed compute budget, where a design wins only by learning more (\suppref{Modeling ablations}).
Each output is read by a query type matched to its structure (\cref{fig:pose-depth}).

Points are dense and local, so independent patch queries decode each patch's up-to-scale 3D points in its camera frame, which also give rays and depth.
A camera belongs to a whole view, so its grid queries are decoded as a set into its pose.
Metric scale belongs to the scene, so one learnable query decodes it.
Separating scale from geometry, as in MapAnything~\cite{KeethMSPZFKZWALLRRRSK2026}, raises AUC@5 by 5.9 points over \mbox{direct metric decoding}.

Poses are predicted in the memory's latent frame, with no fixed reference view, as in $\pi^3$~\cite{WangZZCZLCPSH2025}.
Decoding each view's pose once, rather than a relative pose for every pair ($N^2$~poses for $N$~views), raises AUC@5 by 10.1 points and fits 50\% more images into the budget.

We train with the MapAnything loss on log-normalized quantities, without its confidence weighting, and supervise poses and composed pointmaps only between view pairs, since no view fixes the reference frame (\mbox{\suppref[pr-loss]{Pretraining recipe}}).

\memor spends its compute on full-resolution encoding and keeps decoding cheap; at equal compute, this beats low-resolution encoding with high-resolution decoding, as in D4RT~\cite{ZhangLKRMXSSBHGZZS2026}, by 10 AUC@5 points.

Each query decodes a $16\times16$ patch rather than a pixel, and pretraining supervises only 12.5\% of each view's patches, matching dense supervision in accuracy while training on 15\% more images.
A DPT head~\cite{RanftBK2021} trained afterwards on the frozen backbone removes patch-boundary artifacts at a small fraction of pretraining compute (\mbox{\suppref[ma-dpt-title]{Modeling ablations}}).

\subsection{Controlled architecture comparisons}
\label{sec:architecture-comparison}
\input{tables/architecture}
We compare \memor's memory-based decoding with frame-wise geometry transformers at 1B parameters under one shared recipe that strengthens the baselines (\cref{tab:architecture}).
Initializing the multi-view transformer from DINO alone raises \mbox{VGGT-$\Omega$}'s pose AUC by 13--17 points.
We further examine the role of DINO initialization in \memor in the supplement (\suppref[sc-dino]{Scaling studies}).

At equal compute, \memor trains on the most images, has the lowest point error, and ties the lowest trajectory error, while the strongest frame-wise model leads slightly in pose AUC.
At equal data, \memor needs the least compute.
As \mbox{VGGT-$\Omega$} also argues~\cite{WangCZKSLBNVR2026}, throughput is what matters at a fixed pretraining budget, and this is \memor's edge: its error keeps falling with images seen at every model size (\cref{fig:model-scaling}).

\subsection{Scaling model, data, and training context}
\label{sec:training-scale}
\input{figures/model_scaling}
\paragraph{Model size and images seen.}
Pose and geometry pretraining keeps improving as the memory backbone grows and sees more images (\cref{fig:model-scaling}).
We train five memory backbones from 80M to 12B parameters, initialized from DINOv3~\cite{SimeoVSBOJKSYRMHWWDMSRVTBCMJLB2025}, on 52M images in sets of 2--8 views.
Error keeps falling with images seen at every size, and, similar to findings for vision transformers~\cite{ZhaiKHB2022}, larger backbones are more sample-efficient: the 6B backbone reaches the 760M backbone's final trajectory error with under half the images.
Sizes are compared in the stable phase of a warmup-stable-decay schedule; cooling down the 6B backbone lowers its error but keeps its power-law exponent (\suppref[sc-model]{Scaling studies}).
Our final model uses the 6B backbone, since 12B costs 2.1$\times$ the GPU-hours for 10\% lower trajectory error.

\paragraph{Training stages and context.}
Our final model grows its training context in five stages, from 8 to 1,024 views of 100K--255K pixels and aspect ratios from 1:2 to 2:1, over 3.6B images and 2.4T tokens (54.5K GB300 GPU-hours; \suppref[pr-stages]{Pretraining recipe}).
Stages~1 and~2 train all modules bidirectionally on 2--8 and then 2--64 views.
Stage~3, which we call \emph{readout forcing}, freezes $E$ and the decoders and trains only $W$, encoding each sequence either bidirectionally or causally in up to 32 chunks, half of the sequences each way.
Because the same frozen decoders must read both memories, $W$ learns one representation for offline and online use.
In a controlled ablation, readout forcing raises pose AUC@5 over training all modules by 0.6 points bidirectionally and 1.0 online (\suppref[ma-readout-title]{Modeling ablations}).
Stage~4 trains all modules on up to 128 views with the same split and dynamic sparse global attention, and Stage~5 extends the context to 1,024 views, or about 1M tokens, while long-context pose AUC@5 rises by 2.1 points averaged over bands (\suppref[sc-context]{Scaling studies}).

\subsection{State-of-the-art reconstruction}
\label{sec:reconstruction}
\paragraph{Offline reconstruction.}
\memor is the most accurate feed-forward model on TDX and long contexts (\cref{tab:tdx,tab:long-context}), and, even without bundle adjustment, it matches or outperforms optimization-based pipelines up to 2,048 views.
\input{tables/tdx}
\input{tables/long_context}

\input{figures/past_updates}
\paragraph{Online reconstruction.}
With the same weights, \memor is also the most accurate streaming model, outperforming even loop-closing AMB3R-SLAM (\cref{tab:online}).
Updating past predictions (\cref{fig:past-updates}) brings it near its offline accuracy.
On SLAM benchmarks~\cite{WangA2026a,PatakSP2026}, it matches or outperforms LingBot-Map and HorizonStream on six of the seven datasets within its token budget (\suppref[om-slam]{Online memory}).

\input{tables/online}

%% file: figures/pose_depth.tex
\begin{figure}[!htbp]
\centering
\includegraphics[width=\linewidth]{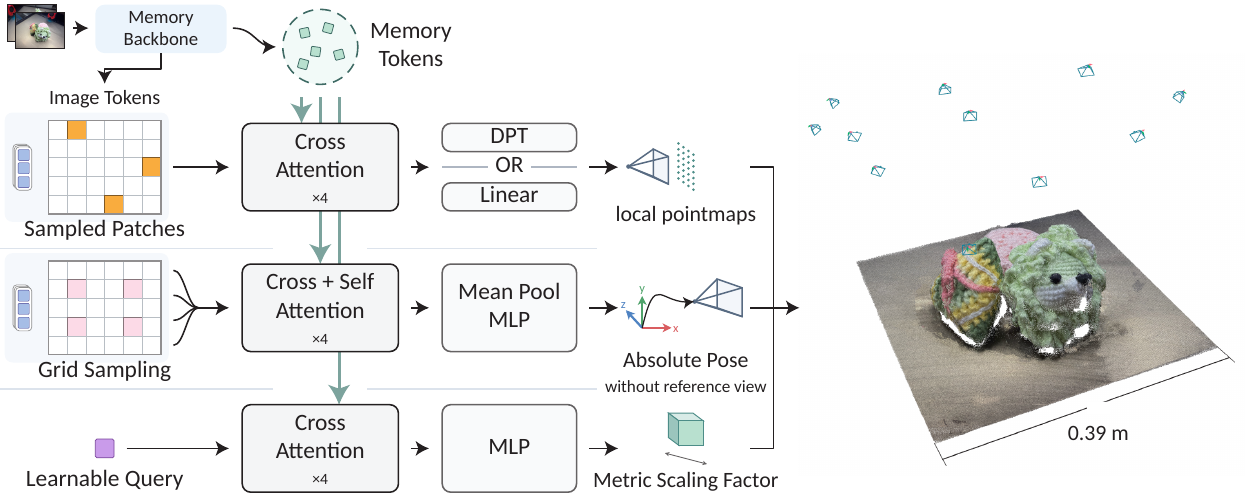}
\caption{\textbf{\memor decodes metric pose and geometry with three query types matched to their structure.}
All decoders cross-attend to the memory tokens through one shared key-value projection.
Queries from sampled patches decode up-to-scale local pointmaps (a linear head during pretraining, a DPT head afterwards); queries on a $4\times$ subsampled grid are decoded as a set and pooled into each view's pose in the memory's latent frame; and one learnable query decodes the metric scale.
Right: poses and scale compose the pointmaps into a metric reconstruction.}
\label{fig:pose-depth}
\end{figure}

%% file: tables/architecture.tex
\begin{table}[!h]
\centering
\caption{\textbf{Under one shared recipe and equal compute, \memor matches the strongest architectures while training on 20--34\% more images per GPU-hour, which matters for pretraining}~(\cref{fig:model-scaling}).
All models have about 1B parameters and dense attention, train on 2--8 views, and are evaluated on TDX with 2--32 views.
Our loss is in \cref{sec:pretraining}; init denotes DINO initialization of the multi-view transformer, as in DA3~\cite{LinCLCLZPGZSFK2026} and MapAnything~\cite{KeethMSPZFKZWALLRRRSK2026}.
Equal data trains for 150K steps on the same 57.6M images; equal compute trains for 65\,h on one 4-GPU GB300 node, so faster models see more images.
Only MapA and \memor learn metric scale, changing AUC by~$\sim$0.4; rel is scale-aligned and other metrics are as in \cref{tab:tdx}; full results are in \suppref[ac-results]{Architecture comparisons}.}
\label{tab:architecture}
\footnotesize
\renewcommand{\arraystretch}{1.05}
\fittabular{7}{l*{6}{c}}{%
\toprule
& \multicolumn{2}{c}{\textbf{Training}} & \multicolumn{2}{c}{\textbf{Pose}} & \multicolumn{1}{c}{\textbf{Points}} & \multicolumn{1}{c}{\textbf{Metric}} \\
\cmidrule(lr){2-3}\cmidrule(lr){4-5}\cmidrule(lr){6-6}\cmidrule(lr){7-7}
\textbf{Methods} & Img.\,(M)$\uparrow$ & GPU-h$\downarrow$ & ATE$\downarrow$ & AUC$\uparrow$ & rel$\downarrow$ & scale$\downarrow$ \\
\midrule
\multicolumn{7}{@{}l}{\textit{Equal data}} \\
VGGT-$\Omega$, original loss & 57.6 & 335 & 0.116 & 36.2 & 0.36 & \nodata \\
VGGT-$\Omega$, our loss & 57.6 & 335 & 0.082 & 44.9 & 0.28 & \nodata \\
VGGT-$\Omega$, our loss + init & 57.6 & 336 & \cellcolor{rankfirst}0.050 & \cellcolor{rankfirst}58.4 & \cellcolor{rankfirst}0.23 & \nodata \\
MapAnything, our loss & 57.6 & 382 & \cellcolor{ranksecond}0.055 & \cellcolor{ranksecond}56.3 & \cellcolor{rankfirst}0.23 & 0.24 \\
\textbf{\memor} & 57.6 & \cellcolor{rankfirst}280 & \cellcolor{ranksecond}0.055 & 55.9 & \cellcolor{ranksecond}0.26 & \cellcolor{rankfirst}0.23 \\
\dashedmidrule
\multicolumn{7}{@{}l}{\textit{Equal compute}} \\
VGGT-$\Omega$, original loss & 43.4 & 260 & 0.132 & 32.7 & 0.40 & \nodata \\
VGGT-$\Omega$, our loss & 43.4 & 260 & 0.100 & 39.6 & 0.30 & \nodata \\
VGGT-$\Omega$, our loss + init & 43.7 & 260 & \cellcolor{rankfirst}0.056 & \cellcolor{rankfirst}56.2 & 0.26 & \nodata \\
MapAnything, our loss & 39.0 & 260 & \cellcolor{ranksecond}0.060 & 54.0 & \cellcolor{ranksecond}0.24 & \cellcolor{rankfirst}0.22 \\
\textbf{\memor} & \cellcolor{rankfirst}52.4 & 260 & \cellcolor{rankfirst}0.056 & \cellcolor{ranksecond}55.2 & \cellcolor{rankfirst}0.22 & 0.24 \\
\bottomrule
}
\end{table}

%% file: figures/model_scaling.tex
\begin{figure}[!htbp]
\centering
\includegraphics[width=\linewidth]{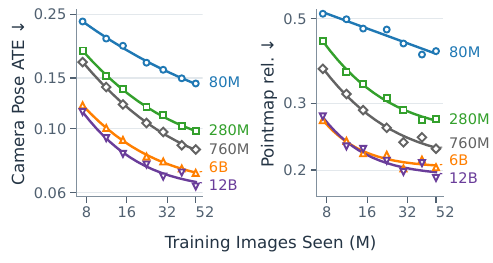}
\caption{\textbf{Pose and geometry error falls with images seen at every backbone size, and larger backbones need fewer images.}
Five memory-backbone sizes are pretrained under one recipe on 2--8 views and evaluated on TDX with 4--32 views.
Left: camera-pose ATE; right: scale-aligned pointmap relative error.
Markers are measured checkpoints, curves are per-model power laws with an error floor, and both axes are logarithmic.}
\label{fig:model-scaling}
\end{figure}

%% file: tables/tdx.tex
\begin{table}[!h]
\centering
\caption{\textbf{\memor is the most accurate feed-forward reconstruction model, and, even without bundle adjustment, it matches or outperforms optimization-based pipelines.}
TDX benchmark (\cref{sec:benchmark}): 23 datasets and 2--128 views; per-dataset results and rankings are in \suppref[bb-tdx-results]{Benchmark breakdowns}.
ATE, AUC (mean of AUC@5, @15, and @30), the ray-direction error err, and the point inlier ratio $\tau$ ($\delta<1.03$) are up to scale; Metric gives the relative error $\mathrm{rel}$ of predicted metric scale and points.
COLMAP and GLOMAP use FlexGlue matches and AnyCalib intrinsics.
\rankkey{rankfirst}{Best} and \rankkey{ranksecond}{second}; \nodata{} is not predicted.}
\label{tab:tdx}
\footnotesize
\renewcommand{\arraystretch}{1.05}
\fittabular{7}{l*{6}{c}}{%
\toprule
& \multicolumn{2}{c}{\textbf{Pose}} & \multicolumn{1}{c}{\textbf{Rays}} & \multicolumn{1}{c}{\textbf{Points}} & \multicolumn{2}{c}{\textbf{Metric}} \\
\cmidrule(lr){2-3}\cmidrule(lr){4-4}\cmidrule(lr){5-5}\cmidrule(lr){6-7}
\textbf{Methods} & ATE$\downarrow$ & AUC$\uparrow$ & err\textdegree$\downarrow$ & $\tau$$\uparrow$ & scale$\downarrow$ & points$\downarrow$ \\
\midrule
GenCeption~\cite{WangZKUWZCHABZS2026} & 0.424 & 13.3 & 32.66 & \phantom{0}1.3 & \nodata & \nodata \\
MapAnything~\cite{KeethMSPZFKZWALLRRRSK2026} & 0.085 & 54.9 & \phantom{0}2.44 & 19.5 & 0.40 & 0.53 \\
MUSt3R~\cite{CabonSACCRL2025} & 0.080 & 58.6 & \phantom{0}2.27 & 27.3 & 0.38 & 0.52 \\
COLMAP~\cite{SchoenF2016,LindeSMP2026,TiradC2025} & 0.144 & 64.5 & 21.19 & \nodata & \nodata & \nodata \\
$\pi^3$X~\cite{WangZZCZLCPSH2025a} & 0.068 & 67.9 & \phantom{0}1.93 & 38.5 & 0.47 & 0.59 \\
DA3-Nested~\cite{LinCLCLZPGZSFK2026} & 0.066 & 69.6 & \phantom{0}3.10 & 33.4 & \cellcolor{ranksecond}0.34 & \cellcolor{ranksecond}0.46 \\
D\'ej\`a View~\cite{BurziFEZLRHHPLGT2026} & 0.068 & 69.6 & \phantom{0}2.17 & 38.2 & \nodata & \nodata \\
Solv3R~\cite{KwakTKOY2026} & 0.062 & 71.6 & \phantom{0}1.79 & \cellcolor{ranksecond}39.1 & \nodata & \nodata \\
GLUEMAP~\cite{PanSP2026} & 0.080 & 72.4 & \phantom{0}2.97 & \nodata & \nodata & \nodata \\
VGGT-$\Omega$~\cite{WangCZKSLBNVR2026} & \cellcolor{ranksecond}0.055 & 72.5 & \cellcolor{ranksecond}\phantom{0}1.70 & 37.5 & \nodata & \nodata \\
GLOMAP~\cite{PanBPS2024,LindeSMP2026,TiradC2025} & 0.087 & \cellcolor{ranksecond}74.9 & \phantom{0}9.46 & \nodata & \nodata & \nodata \\
\textbf{\memor} & \cellcolor{rankfirst}0.030 & \cellcolor{rankfirst}79.7 & \cellcolor{rankfirst}\phantom{0}0.79 & \cellcolor{rankfirst}54.6 & \cellcolor{rankfirst}0.22 & \cellcolor{rankfirst}0.26 \\
\bottomrule
}
\end{table}

%% file: tables/long_context.tex
\begin{table}[!h]
\centering
\caption{\textbf{\memor leads every feed-forward model on long contexts, and, even without bundle adjustment, it matches or outperforms SfM on up to 2,048 views.}
Long-context Benchmark (\cref{sec:benchmark}): B1--B2 averages the bands of 2--512 and 513--1,024 views, and B3 has \mbox{1,025--2,048} views; we show the three strongest feed-forward baselines and rank each group as in \cref{tab:tdx}.
All bands, baselines, metrics, and per-dataset results are in \suppref[bb-long-context-results]{Benchmark breakdowns}.
BA refines poses and focal lengths in COLMAP.}
\label{tab:long-context}
\footnotesize
\renewcommand{\arraystretch}{1.05}
\fittabular{7}{l*{6}{c}}{%
\toprule
& \multicolumn{3}{c}{\textbf{B1--B2}} & \multicolumn{3}{c}{\textbf{B3}} \\
\cmidrule(lr){2-4}\cmidrule(lr){5-7}
\textbf{Methods} & ATE$\downarrow$ & AUC$\uparrow$ & err\textdegree$\downarrow$ & ATE$\downarrow$ & AUC$\uparrow$ & err\textdegree$\downarrow$ \\
\midrule
\multicolumn{7}{@{}l}{\textit{Feed-forward}} \\
VGGT-$\Omega$~\cite{WangCZKSLBNVR2026} & 0.178 & 54.1 & \cellcolor{ranksecond}\phantom{0}1.38 & 0.274 & 41.7 & \cellcolor{ranksecond}1.75 \\
D\'ej\`a View~\cite{BurziFEZLRHHPLGT2026} & 0.137 & 59.6 & \phantom{0}3.28 & 0.206 & 51.6 & 4.55 \\
Solv3R~\cite{KwakTKOY2026} & \cellcolor{ranksecond}0.131 & \cellcolor{ranksecond}62.7 & \phantom{0}3.27 & \cellcolor{ranksecond}0.192 & \cellcolor{ranksecond}55.9 & 4.49 \\
\textbf{\memor} & \cellcolor{rankfirst}0.073 & \cellcolor{rankfirst}72.9 & \cellcolor{rankfirst}\phantom{0}0.55 & \cellcolor{rankfirst}0.111 & \cellcolor{rankfirst}67.2 & \cellcolor{rankfirst}0.49 \\
\dashedmidrule
\multicolumn{7}{@{}l}{\textit{Optimization-based}} \\
VGGT-$\Omega$ + BA & \cellcolor{ranksecond}0.173 & 59.1 & \phantom{0}1.97 & 0.264 & 47.6 & 3.53 \\
COLMAP~\cite{SchoenF2016,LindeSMP2026,TiradC2025} & 0.223 & \cellcolor{ranksecond}67.7 & 11.22 & \cellcolor{ranksecond}0.252 & \cellcolor{ranksecond}66.5 & 4.81 \\
GLOMAP~\cite{PanBPS2024,LindeSMP2026,TiradC2025} & 0.237 & 66.3 & \phantom{0}2.96 & 0.318 & 60.4 & \cellcolor{ranksecond}1.44 \\
GLUEMAP~\cite{PanSP2026} & 0.237 & 67.6 & \cellcolor{ranksecond}\phantom{0}1.16 & 0.334 & 62.3 & 2.77 \\
\textbf{\memor + BA} & \cellcolor{rankfirst}0.069 & \cellcolor{rankfirst}76.3 & \cellcolor{rankfirst}\phantom{0}0.54 & \cellcolor{rankfirst}0.107 & \cellcolor{rankfirst}71.6 & \cellcolor{rankfirst}0.47 \\
\bottomrule
}
\end{table}

%% file: figures/past_updates.tex
\begin{figure}[!htbp]
\centering
\includegraphics[width=.93\linewidth]{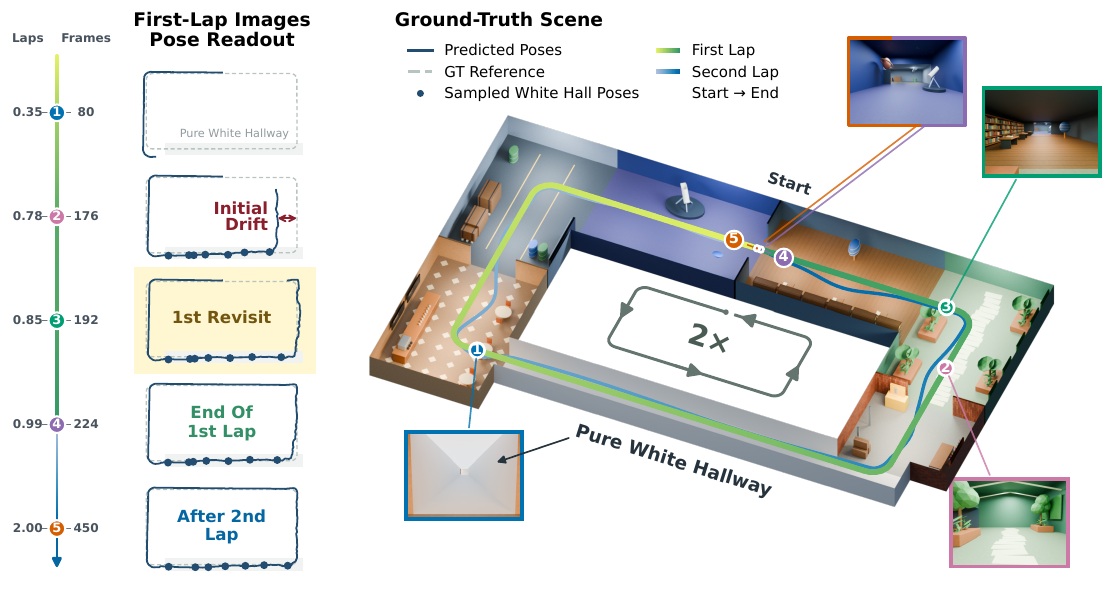}
\caption{\textbf{\memor's rolling causal mode and memory-based decoding let it update past predictions as new views arrive.}
Right: a synthetic camera circles a scene twice, crossing a featureless white hallway.
Left: poses of the first-lap views seen so far, decoded from the memory after 80 to 450 frames (markers 1--5), against ground truth (dashed) under one fixed Sim(3).
Poses drift in the hallway (\textcolor[HTML]{CC79A7}{\textbf{2}}) and are corrected once the camera revisits earlier content (\textcolor[HTML]{009E73}{\textbf{3}}), like a loop closure; the second lap refines them (\textcolor[HTML]{D55E00}{\textbf{5}}).}
\label{fig:past-updates}
\end{figure}

%% file: tables/online.tex
\begin{table}[!h]
\centering
\caption{\textbf{\memor is the most accurate streaming model, and its ability to update past predictions further improves accuracy.}
Benchmark and metrics as in \cref{tab:tdx}, ranked within each group; baselines use official settings, and \nodata{} is not predicted.
Online, \memor decodes the last 32 views from the current memory as each view arrives, aligns them to the trajectory so far, and keeps the newest.
With past updates, it decodes every view again from the final memory, built in causal chunks of 1 or 32 views; MUSt3R also predicts every view from its final memory, HorizonStream and AMB3R-SLAM update past poses by loop closure, and the gray row is \memor's bidirectional, offline reference.}
\label{tab:online}
\footnotesize
\renewcommand{\arraystretch}{1.05}
\fittabular{7}{l*{6}{c}}{%
\toprule
& \multicolumn{2}{c}{\textbf{Pose}} & \multicolumn{1}{c}{\textbf{Rays}} & \multicolumn{1}{c}{\textbf{Points}} & \multicolumn{2}{c}{\textbf{Metric}} \\
\cmidrule(lr){2-3}\cmidrule(lr){4-4}\cmidrule(lr){5-5}\cmidrule(lr){6-7}
\textbf{Methods} & ATE$\downarrow$ & AUC$\uparrow$ & err\textdegree$\downarrow$ & $\tau$$\uparrow$ & scale$\downarrow$ & points$\downarrow$ \\
\midrule
\multicolumn{7}{@{}l}{\textit{Each view predicted once}} \\
LingBot-Map~\cite{ChenGZCXWRCZSYX2026} & 0.089 & 56.0 & 2.01 & 20.0 & \nodata & \nodata \\
\textbf{\memor, online} & \cellcolor{rankfirst}0.056 & \cellcolor{rankfirst}71.0 & \cellcolor{rankfirst}0.99 & \cellcolor{rankfirst}35.3 & 0.27 & 0.34 \\
\dashedmidrule
\multicolumn{7}{@{}l}{\textit{Past view predictions updated}} \\
MUSt3R~\cite{CabonSACCRL2025} & 0.080 & 58.6 & 2.27 & 27.3 & 0.38 & 0.52 \\
HorizonStream~\cite{ChengTYDCDGYRZCW2026} & 0.181 & 43.5 & 2.64 & 17.5 & 0.79 & 0.99 \\
AMB3R-SLAM~\cite{WangA2026a} & 0.076 & 62.6 & 2.65 & 27.4 & \nodata & \nodata \\
\textbf{\memor, 1-view chunks} & \cellcolor{ranksecond}0.042 & \cellcolor{ranksecond}73.7 & \cellcolor{ranksecond}0.91 & \cellcolor{ranksecond}48.8 & \cellcolor{ranksecond}0.24 & \cellcolor{ranksecond}0.29 \\
\textbf{\memor, 32-view chunks} & \cellcolor{rankfirst}0.029 & \cellcolor{rankfirst}79.8 & \cellcolor{rankfirst}0.79 & \cellcolor{rankfirst}54.6 & \cellcolor{rankfirst}0.22 & \cellcolor{rankfirst}0.26 \\
\refval{\memor, bidirectional} & \refval{0.030} & \refval{79.7} & \refval{0.79} & \refval{54.6} & \refval{0.22} & \refval{0.26} \\
\bottomrule
}
\end{table}

%% file: sec/5_transfer.tex
\section{Transfer to Spatial Intelligence Tasks}
\label{sec:transfer}
Pretrained only for pose and geometry, \memor's memory also serves 4D tracking, 3D language grounding, navigation, and static plus dynamic novel view synthesis.
We freeze the 6B backbone and train only the decoder that queries its memory (\cref{fig:decoding}).
The tracking, grounding, and navigation decoders start from DINOv3 weights and each use under 5\% of the pretraining GPU-hours.
The two-way view-synthesis decoders start from random weights and use about 5\% per run.
We compare each decoder with task-specific methods.

These tasks also gain from more pretraining: across five cooled-down checkpoints of one 1B \memor run, from 9M to 74M images, decoders trained on a fixed budget improve on all four tasks as pretraining pose error falls (\cref{fig:teaser}, right; \suppref[sc-transfer]{Scaling studies}).
\input{sec/tasks/tracking}
\input{sec/tasks/grounding}
\input{sec/tasks/navigation}
\input{sec/tasks/view_synthesis}
\FloatBarrier

%% file: sec/tasks/tracking.tex
\subsection{4D tracking}
\label{sec:tracking}
\input{figures/tracking}
\input{tables/tracking}
From the same frozen memory and query interface, \memor tracks points in 4D both offline and online (\cref{fig:tracking}).
Its tracking decoder starts as a copy of the local pointmap decoder and learns only how points move across time and cameras.
We train it on internal metric data, mostly of dynamic scenes, with under 2\% of the pretraining GPU-hours (\suppref[tr-training]{4D tracking}).
Offline, on WorldTrack~\cite{FengZWYYBDK2025}, \memor leads on all four metrics, with 84.3 APD on moving points against 77.3 for OpenD4RT and 83.5 over all points against 82.4 for SM4RT (\cref{tab:tracking}).
Although the decoder is trained only on memory built offline, it runs online without retraining, because readout forcing during pretraining gives the memory one representation for offline and online use (\cref{sec:training-scale}).
No feed-forward 4D tracker runs online, so we pair the streaming reconstructor LingBot-Map~\cite{ChenGZCXWRCZSYX2026} with the online point tracker TAPNext++~\cite{JungZSDGTCTT2026} as a baseline.
Online, \memor outperforms this baseline on every metric and nearly matches its own offline accuracy.

%% file: figures/tracking.tex
\begin{figure}[!htbp]
\centering
\includegraphics[width=\linewidth]{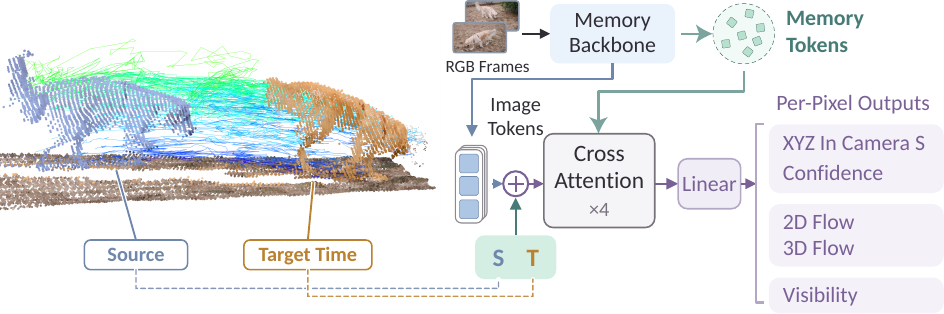}
\caption{\textbf{\memor decodes 4D motion from frozen scene memory.}
Each query starts from a patch token of the source image ($S$) and adds an embedding shared by all its patches for a given target time ($T$).
Unlike D4RT~\cite{ZhangLKRMXSSBHGZZS2026}, which embeds timesteps, \memor averages the memory patch tokens of $S$ and $T$ separately and combines the two summaries with an MLP.
This lets a query identify both views even in an unordered collection.
The decoder attends to the memory and predicts each pixel's 3D position at $T$ in the source camera's frame, along with 2D and 3D flow, visibility, and confidence.}
\label{fig:tracking}
\end{figure}

%% file: tables/tracking.tex
\begin{table}[!htbp]
\centering
\caption{\textbf{With a frozen memory backbone, \memor leads on all four WorldTrack metrics offline and online.}
WorldTrack~\cite{FengZWYYBDK2025}: 64-frame videos from four datasets, with first-frame queries tracked in the first camera's frame.
APD (\%) and EPE (m) follow median scale alignment over all and dynamic points and are averaged over datasets.
Online, \memor adds 16 frames at a time to its causal memory and outputs their tracks once.
Per-dataset results and more baselines are in \suppref[tr-results]{4D tracking}.}
\label{tab:tracking}
\footnotesize
\renewcommand{\arraystretch}{1.05}
\fittabular{5}{l*{4}{c}}{%
\toprule
& \multicolumn{2}{c}{\textbf{APD}$\uparrow$} & \multicolumn{2}{c}{\textbf{EPE}$\downarrow$} \\
\cmidrule(lr){2-3}\cmidrule(lr){4-5}
\textbf{Methods} & All & Dyn. & All & Dyn. \\
\midrule
\multicolumn{5}{@{}l}{\textit{Offline}} \\
St4RTrack~\cite{FengZWYYBDK2025} & 71.3 & 74.4 & 0.282 & \cellcolor{ranksecond}0.229 \\
OpenD4RT~\cite{SIIRH2026} & 74.2 & \cellcolor{ranksecond}77.3 & 0.252 & 0.233 \\
Point4D~\cite{JeonKRT2026} & 78.4 & 76.3 & 0.226 & 0.240 \\
SM4RT~\cite{LinZZWZL2026} & \cellcolor{ranksecond}82.4 & 77.1 & \cellcolor{ranksecond}0.187 & 0.241 \\
\textbf{\memor} & \cellcolor{rankfirst}83.5 & \cellcolor{rankfirst}84.3 & \cellcolor{rankfirst}0.164 & \cellcolor{rankfirst}0.141 \\
\dashedmidrule
\multicolumn{5}{@{}l}{\textit{Online}} \\
LingBot-Map + TAPNext++ & 71.4 & 70.8 & 0.292 & 0.306 \\
\textbf{\memor, online} & \cellcolor{rankfirst}82.3 & \cellcolor{rankfirst}83.2 & \cellcolor{rankfirst}0.176 & \cellcolor{rankfirst}0.150 \\
\bottomrule
}
\end{table}

%% file: sec/tasks/grounding.tex
\subsection{3D language grounding}
\label{sec:grounding}
\input{figures/grounding}
\input{tables/grounding}
\memor's pretraining never sees language, yet training only a grounding decoder and the pretrained Jina CLIP text encoder~\cite{KoukoMGWMMSAMOGWWX2024} lets \memor ground language from its frozen memory; VLM-based methods instead fine-tune their backbones and attend jointly over all input images for each description~\cite{ZhengHLW2025,LinJLF2026,YuQKZWZY2026}.
Because the decoder scores each queried 3D point independently, the memory itself must encode where objects are and how they relate to each other and to the viewer (\cref{fig:grounding}).
3D grounding methods usually train on whole-scene annotations, whereas \memor learns from frame-level referential masks: each description queries only the points that \memor predicts for its annotated frame, so training never relates objects across views.
Tested directly on whole scenes, \memor outperforms 2D-trained methods on 3D open-vocabulary segmentation and the 3D-trained VG LLM on ScanRefer (\cref{tab:grounding}).
Scene-level 3D training then puts it ahead of 3D-trained methods on segmentation and of every multi-view image method on ScanRefer.
\memor can take a viewing camera pose as input, which resolves viewer-relative words such as ``left'' and ``behind'' and raises accuracy at IoU 0.25 to 68.7.
The pose need not belong to an input image, so an agent using \memor as a tool can ground descriptions from its own viewpoint, or from a top-down or inverted camera (\suppref[lg-viewpoints]{3D language grounding}).

%% file: figures/grounding.tex
\begin{figure}[!htbp]
\centering
\includegraphics[width=\linewidth]{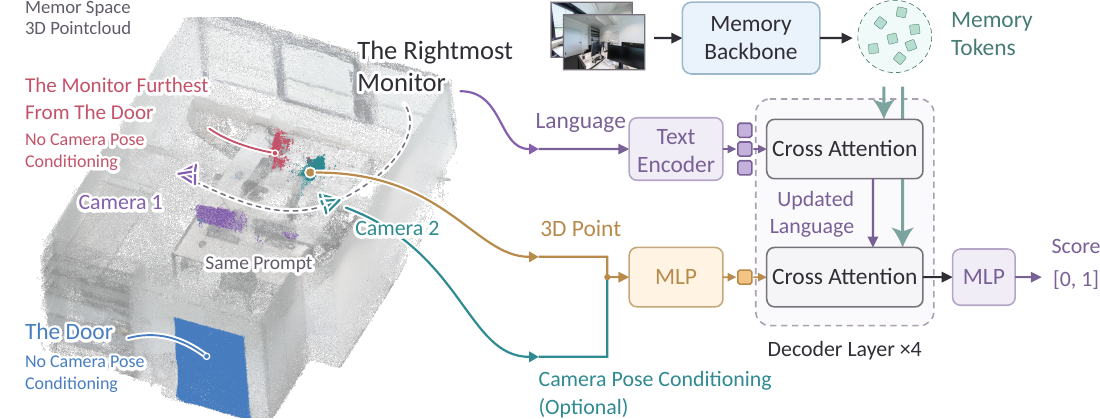}
\caption{\textbf{\memor grounds language in its own 3D reconstruction by querying its frozen memory with 3D points.}
Given a language query, its text tokens cross-attend to the memory, and each 3D point, embedded by an MLP with no point-cloud encoder, cross-attends to both independently of other points.
For the same query, conditioning on \textcolor[HTML]{835FAE}{Camera~1} or \textcolor[HTML]{2F8B91}{Camera~2} selects a different monitor, the rightmost from that viewpoint.
Without a camera, \memor also grounds the \textcolor[HTML]{487EC0}{door} and the \textcolor[HTML]{C45369}{monitor} farthest from it.}
\label{fig:grounding}
\end{figure}

%% file: tables/grounding.tex
\begin{table}[!htbp]
\centering
\caption{\textbf{Using a frozen memory backbone, \memor grounds language in whole 3D scenes and is the strongest method that takes only images.
\memor can also take a viewing camera pose as input.}
ScanRefer~\cite{ChenCN2020}: accuracy at IoU 0.25 and 0.5 of boxes read directly from the predicted 3D mask.
OVSS~\cite{AlamaBHKQWHKS2025,AlamaJBKWS2026}: 3D open-vocabulary segmentation mIoU and frequency-weighted mIoU over ScanNet~\cite{DaiCSHFN2017}, ScanNet++~\cite{YeshwLND2023}, and Replica~\cite{StraubWM2019}, with 32 frames per scene.
Image baselines use ground-truth cameras, while \memor scores its own reconstruction, Sim(3)-aligned for evaluation.
Ranks are within groups; rows with the annotator's viewing camera are unranked.
Protocols, per-dataset results, and proposal-refined results are in \suppref{3D language grounding}.}
\label{tab:grounding}
\scriptsize
\renewcommand{\arraystretch}{1.05}
\begin{minipage}[t]{0.546\linewidth}\vspace{0pt}
\fittabular{3}{lcc}{%
\toprule
\textbf{ScanRefer}~\cite{ChenCN2020} & @0.25$\uparrow$ & @0.5$\uparrow$ \\
\midrule
\multicolumn{3}{@{}l}{\rlap{\textit{Trained with 2D labels}}} \\
\textbf{\memor} & 45.1 & 26.9 \\
\quad + viewing cam.\ orientation & 51.1 & 29.6 \\
\quad + viewing cam.\ pose & 55.1 & 31.2 \\
\midrule
\multicolumn{3}{@{}l}{\rlap{\textit{3D inputs, trained with 3D labels}}} \\
S4VY~\cite{ZhangLKWC2026} & 48.2 & 40.0 \\
Qwen-3D 7B~\cite{LinJLF2026} & \cellcolor{ranksecond}62.8 & \cellcolor{ranksecond}54.7 \\
UniVLG~\cite{JainSWAMSMF2025} & \cellcolor{rankfirst}63.5 & \cellcolor{rankfirst}56.4 \\
\dashedmidrule
\multicolumn{3}{@{}l}{\rlap{\textit{Image inputs, trained with 3D labels}}} \\
VG LLM~\cite{ZhengHLW2025} & 41.6 & 14.9 \\
CoordRefer~\cite{LiZCCWZ2026} & \cellcolor{ranksecond}51.1 & \cellcolor{ranksecond}23.6 \\
\textbf{\memor} & \cellcolor{rankfirst}58.6 & \cellcolor{rankfirst}38.0 \\
\quad + viewing cam.\ orientation & 63.1 & 40.7 \\
\quad + viewing cam.\ pose & 68.7 & 43.4 \\
\bottomrule
}
\end{minipage}\hfill
\begin{minipage}[t]{0.444\linewidth}\vspace{0pt}
\fittabular{3}{lcc}{%
\toprule
\textbf{OVSS}~\cite{AlamaBHKQWHKS2025,AlamaJBKWS2026} & mIoU$\uparrow$ & f-mIoU$\uparrow$ \\
\midrule
\multicolumn{3}{@{}l}{\rlap{\textit{Trained with 2D labels}}} \\
RADSeg~\cite{AlamaJBKWS2026} & 37.6 & 56.0 \\
SAM 3.1~\cite{CarioGHDHSRAKHLMGKMGWSRAMXWZMHDVPLLKCDRSZF2026} & \cellcolor{ranksecond}42.9 & \cellcolor{ranksecond}58.9 \\
\textbf{\memor} & \cellcolor{rankfirst}44.0 & \cellcolor{rankfirst}60.1 \\
\midrule
\multicolumn{3}{@{}l}{\rlap{\textit{Trained with 3D labels}}} \\
Qwen-3D 7B~\cite{LinJLF2026} & 29.6 & 46.8 \\
S4VY~\cite{ZhangLKWC2026} & 30.5 & 47.8 \\
UniVLG~\cite{JainSWAMSMF2025} & \cellcolor{ranksecond}34.9 & \cellcolor{ranksecond}56.0 \\
\textbf{\memor} & \cellcolor{rankfirst}52.9 & \cellcolor{rankfirst}68.4 \\
\bottomrule
}
\end{minipage}
\end{table}

%% file: sec/tasks/navigation.tex
\subsection{Robot navigation}
\label{sec:navigation}
\input{figures/navigation}
\input{tables/navigation}
A robot navigation stack chains odometry, mapping, and collision-aware planning, while \memor performs all three latently with its frozen memory, using odometry only for metric scale (\cref{fig:navigation}).
The memory holds the scene's geometry, its decoded camera poses give the ego-motion, and planning is the generative case of flexible decoding: noisy waypoint queries, decoded as a set, are denoised into future poses toward a goal.
We train only this decoder, on internal metric data, with under 3\% of the pretraining GPU-hours.
It nonetheless outperforms every navigation policy trained without reinforcement learning (RL), including VAMOS and OmniVLA, which, unlike \memor's decoder, train on TartanDrive (\cref{tab:navigation}).
Among RL-trained policies, only ABot-N1 does better on PointBench.
RL post-training could also be applied to \memor's decoder.

Off-road, \memor's open-loop paths cost nearly as little per meter as the human drive and less than MPPI on the multi-sensor scoring costmap, though MPPI progresses further toward the goal (\suppref[nav-tartandrive]{Robot navigation}).
A longer memory helps: with the same checkpoint and tracker, 16 views instead of 8 raise PointBench success by 2.9 points indoors and 1.3 outdoors.

%% file: figures/navigation.tex
\begin{figure}[!htbp]
\centering
\includegraphics[width=.98\linewidth]{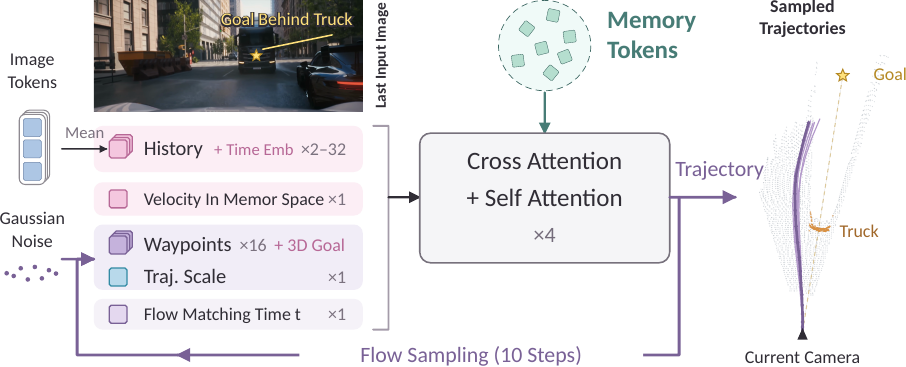}
\caption{\textbf{\memor plans from its frozen memory, inferring its own ego-motion and denoising waypoint queries into a trajectory.}
\memor's memory is unordered and has no notion of physical time, which embodiment requires.
The decoder therefore also reads a short history of recent views, each embedded by pooling its image tokens and tagged with its capture time.
The ego velocity comes from the poses \memor decodes from the memory.
Sixteen noisy waypoint tokens carrying a 3D goal attend to the history and velocity tokens, cross-attend to the memory, and are denoised into future camera poses in ten flow steps.
Here, \memor steers around an oncoming truck toward a goal behind it.%
\space We thank \href{https://www.instagram.com/alireza_vfx/}{\mbox{@alireza\_vfx}} for permission to use the video.%
}
\label{fig:navigation}
\end{figure}

%% file: tables/navigation.tex
\begin{table}[!htbp]
\centering
\caption{\textbf{Using a frozen memory backbone and no RL, \memor outperforms every navigation policy trained without RL and every RL-trained one except ABot-N1.}
PointBench~\cite{GongGHKLLLLLLLMSTWYGGGLPYYGGHJPSYZCHMSYZCMSTZCWTX2026}: closed-loop success rate (\%) over 240 indoor (In.)\ and 225 outdoor (Out.)\ episodes; baselines are as reported, and \memor executes its paths with an MPPI tracker~\cite{WilliDGRT2016} that sees only its planned waypoints and the robot's state.
TartanDrive 2.0~\cite{SivapMGTNWSWS2024}: open-loop cost per meter on the TravSUITE costmap~\cite{TriesSFWS2026} divided by goal progress, averaged over goals 50, 100, and 200\,m away, scoring every method on the same queries.
RL and non-RL methods are ranked separately; gray rows are unranked references.
\memor uses 16 views.
Per-split results and more baselines are in \suppref{Robot navigation}.}
\label{tab:navigation}
\footnotesize
\renewcommand{\arraystretch}{1.05}
\begin{minipage}[t]{0.465\linewidth}\vspace{0pt}
\fittabular{3}{lcc}{%
\toprule
\textbf{PointBench} & In.$\uparrow$ & Out.$\uparrow$ \\
\midrule
SocialNav-RL~\cite{SocialNav2025} & 42.5 & 72.0 \\
ABot-N0-RL~\cite{ABotN02026} & \cellcolor{ranksecond}89.6 & \cellcolor{ranksecond}76.9 \\
ABot-N1-RL~\cite{GongGHKLLLLLLLMSTWYGGGLPYYGGHJPSYZCHMSYZCMSTZCWTX2026} & \cellcolor{rankfirst}95.4 & \cellcolor{rankfirst}92.9 \\
\dashedmidrule
ViNT~\cite{Shah2023ViNT} & \cellcolor{ranksecond}27.9 & \cellcolor{ranksecond}62.2 \\
NoMaD~\cite{SridhSGL2024} & 20.0 & 56.0 \\
CityWalker~\cite{CityWalker2024} & 21.7 & 48.9 \\
\textbf{\memor} & \cellcolor{rankfirst}90.4 & \cellcolor{rankfirst}77.3 \\
\bottomrule
}
\end{minipage}\hfill
\begin{minipage}[t]{0.52\linewidth}\vspace{0pt}
\fittabular{2}{lc}{%
\toprule
\textbf{TartanDrive 2.0} & Score$\downarrow$ \\
\midrule
\refval{Human reference}~\cite{SivapMGTNWSWS2024} & \refval{0.94} \\
\refval{Multi-sensor MPPI}~\cite{WilliDGRT2016,TriesSFWS2026} & \refval{1.12} \\
Alpamayo2-Super-RL~\cite{NVIDIA2026Alpamayo2Super} & \cellcolor{rankfirst}1.62 \\
\dashedmidrule
NoMaD~\cite{SridhSGL2024} & 4.54 \\
OmniVLA~\cite{HirosGSL2026} & 4.89 \\
VAMOS~\cite{CastrRGSBZSTRMBG2026} & \cellcolor{ranksecond}1.81 \\
\textbf{\memor} & \cellcolor{rankfirst}1.11 \\
\bottomrule
}
\end{minipage}
\end{table}

%% file: sec/tasks/view_synthesis.tex
\subsection{Novel view synthesis}
\label{sec:view-synthesis}
\input{figures/view_synthesis}
\begin{table}[!htbp]
\input{tables/view_synthesis}
\par\vspace{\floatsep}
\input{tables/dynamic_view_synthesis}
\end{table}
\memor's pretraining never renders images, yet training only a view-synthesis decoder on its frozen memory outperforms specialized models trained end to end (\cref{fig:view-synthesis,tab:view-synthesis,tab:dynamic-view-synthesis}).
Because pose and geometry supervision need not preserve fine appearance, we add a zero-initialized patch embedding of each input image to a private copy of the memory tokens, leaving the backbone and all other \mbox{decoders unchanged}.

Following LagerNVS~\cite{SzymaCWRV2026}, randomly initialized two-way decoders read this memory with Pl\"ucker-ray queries expressed relative to the first input view.
We train pixel-space regression and flow-matching decoders jointly in one run and a latent-space flow-matching decoder over the Wan2.1 VAE~\cite{WanTeam2025} in another, each with about 5\% of the pretraining GPU-hours and no text prompt or pretrained image or video generator (\suppref[vs-training]{View synthesis}).

On static TDX scenes without input cameras, the regression decoder leads every baseline on PSNR and LPIPS, including methods given ground-truth input cameras, and widens its advantage as context grows to 128 views (\cref{tab:view-synthesis}).

\Needspace{4\baselineskip}
The flow decoders trade pixelwise accuracy for detail in unseen regions.
Latent flow achieves the best DreamSim, ahead of video-diffusion baselines such as RoGe~\cite{LangKHW2026}.

As in 4D tracking (\cref{sec:tracking}), readout forcing during pretraining lets us use all three view-synthesis decoders on rolling causal memory without having to train them for the online setting.
On the 12 TDX datasets evaluated at 128 views in our streaming study, the regression decoder achieves 0.368 LPIPS one frame at a time and matches its offline score of 0.356 with 16-view chunks (\suppref{View synthesis}).

The same frozen memory extends to dynamic 4D view synthesis when queries and memory tokens also carry capture time (\cref{tab:dynamic-view-synthesis}).
After fine-tuning only the pixel-space decoders on dynamic multi-camera videos, unposed \memor outperforms both video-diffusion baselines such as SpaceTimePilot~\cite{HuangJCGWLH2026} and posed FL4N across reverse, zigzag, slow-motion, and bullet-time trajectories.
Removing capture-time conditioning drops average PSNR by 3.0~dB (\suppref{View synthesis}), showing that the frozen geometric memory retains dynamic structure that time-indexed queries can read out.
As in the static setting, the dynamic flow decoder trades PSNR for sharper synthesis in moving regions while matching posed FL4N on LPIPS without input cameras.

%% file: figures/view_synthesis.tex
\begin{figure}[!htbp]
\centering
\includegraphics[width=\linewidth]{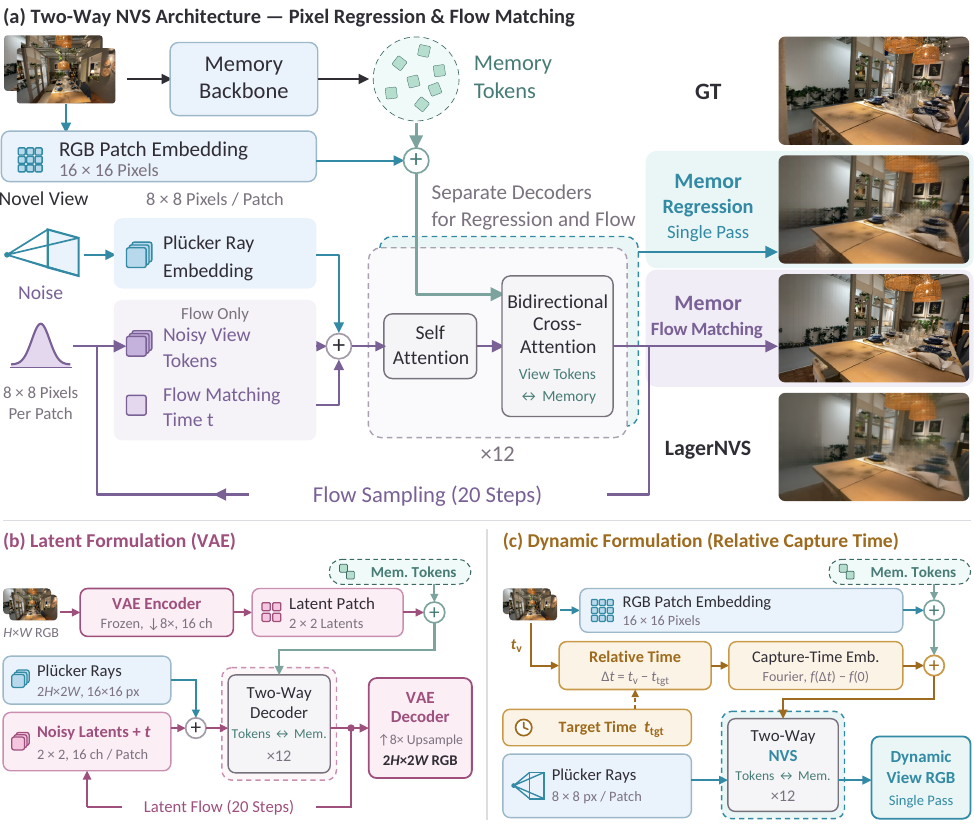}
\caption{\textbf{\memor synthesizes static and dynamic novel views from its frozen memory through two-way regression and flow-matching decoders.}
(a)~In pixel space, a 16$\times$16 RGB patch embedding is added to a private copy of the memory tokens while 12 self- and bidirectional cross-attention layers read Pl\"ucker-ray queries (and noisy view tokens with flow time $t$ for 20-step flow matching); right shows renders of one target against LagerNVS~\cite{SzymaCWRV2026}.
(b)~In latent space, a frozen $\downarrow 8\times$ VAE encodes and decodes 20-step flow matching to $2H\times 2W$ RGB.
(c)~For dynamic scenes, Fourier embeddings of relative capture time ($\Delta t = t_v - t_{\text{tgt}}$) condition the memory tokens for independent camera and time control.}
\label{fig:view-synthesis}
\end{figure}

%% file: tables/view_synthesis.tex
\begingroup
\centering
\caption{\textbf{From its frozen memory, without needing any input cameras, \memor leads on PSNR and LPIPS across 4--128 views and achieves the best DreamSim of all methods.}
TDX-Static-14 benchmark (14 static or mostly static datasets, averaged over $N \in \{4, 8, 16, 32, 64, 128\}$ views, plus long-context LPIPS at $N \in \{64, 128\}$; failure-counted).
All methods receive images and target poses relative to the first input view; only the upper group also receives ground-truth input cameras.
AnySplat and ZipSplat fail on 3.4\% and 19.8\% of sets, respectively; all other methods succeed on every set.
LPIPS uses VGG~\cite{ZhangIESW2018} and DSim is DreamSim~\cite{FuTSCZDI2023}.
\rankkey{rankfirst}{Best} and \rankkey{ranksecond}{second} per group; per-$N$ and causal streaming breakdowns are in \suppref[vs-results]{View synthesis}.}
\label{tab:view-synthesis}
\footnotesize
\renewcommand{\arraystretch}{1.04}
\fittabular{6}{l*{5}{c}}{%
\toprule
& \multicolumn{4}{c}{\textbf{All $N$ (4--128)}} & \textbf{64--128} \\
\cmidrule(lr){2-5}\cmidrule(lr){6-6}
\textbf{Methods} & PSNR$\uparrow$ & SSIM$\uparrow$ & LPIPS$\downarrow$ & DSim$\downarrow$ & LPIPS$\downarrow$ \\
\midrule
\multicolumn{6}{@{}l}{\textit{With ground-truth input cameras}} \\
FrameCrafter~\cite{WuVJNR2026} & 17.12 & 0.552 & 0.422 & 0.161 & 0.388 \\
SEVA~\cite{ZhouGVVYBTRJ2025} & 17.88 & 0.549 & 0.381 & 0.143 & 0.443 \\
GenRec~\cite{CelenJHTP2026} & 18.45 & 0.575 & 0.366 & 0.189 & 0.433 \\
ReSplat~\cite{XuBGP2026} & 19.97 & \cellcolor{ranksecond}0.659 & 0.400 & 0.220 & 0.485 \\
FL4N~\cite{HongYASKSKKKHK2026} & 21.46 & 0.658 & 0.325 & 0.144 & 0.332 \\
RoGe~\cite{LangKHW2026} & \cellcolor{ranksecond}21.75 & 0.652 & \cellcolor{ranksecond}0.324 & \cellcolor{rankfirst}0.098 & \cellcolor{ranksecond}0.327 \\
LagerNVS~\cite{SzymaCWRV2026} & \cellcolor{rankfirst}22.02 & \cellcolor{rankfirst}0.673 & \cellcolor{rankfirst}0.311 & \cellcolor{ranksecond}0.139 & \cellcolor{rankfirst}0.318 \\
\dashedmidrule
\multicolumn{6}{@{}l}{\textit{Without input cameras}} \\
AnySplat~\cite{JiangMXLRJXYPZLD2025} & 12.92 & 0.448 & 0.489 & 0.259 & 0.530 \\
ZipSplat~\cite{VeichHBP2026} & 16.33 & 0.457 & 0.501 & 0.346 & 0.573 \\
FL4N~\cite{HongYASKSKKKHK2026} & 18.48 & 0.578 & 0.429 & 0.235 & 0.437 \\
LagerNVS~\cite{SzymaCWRV2026} & \cellcolor{ranksecond}20.78 & \cellcolor{ranksecond}0.643 & 0.360 & 0.207 & 0.375 \\
\textbf{\memor, pixel reg.} & \cellcolor{rankfirst}22.86 & \cellcolor{rankfirst}0.663 & \cellcolor{rankfirst}0.306 & 0.135 & \cellcolor{rankfirst}0.300 \\
\textbf{\memor, pixel flow} & 19.69 & 0.566 & 0.343 & \cellcolor{ranksecond}0.081 & 0.342 \\
\textbf{\memor, latent flow} & 19.39 & 0.572 & \cellcolor{ranksecond}0.337 & \cellcolor{rankfirst}0.077 & \cellcolor{ranksecond}0.337 \\
\bottomrule
}
\par\endgroup

%% file: tables/dynamic_view_synthesis.tex
\begingroup
\captionsetup{type=table}
\centering
\caption{\textbf{Adding capture-time queries to the frozen memory puts \memor ahead of video-diffusion and posed 4D baselines on Cam$\times$Time.}
32 scenes, 81 input frames ($832\times 480$, SpaceTimePilot scorer~\cite{HuangJCGWLH2026}): PSNR (dB) on direction (reverse and zigzag), speed (slow motion), and bullet-time controls, plus overall average PSNR, SSIM, and LPIPS.
Only FL4N (posed) receives ground-truth input cameras; all other rows take images alone.
\rankkey{rankfirst}{Best} and \rankkey{ranksecond}{second} overall; additional results, the no-time ablation, and published baselines are in \suppref{View synthesis}.}
\label{tab:dynamic-view-synthesis}
\footnotesize
\renewcommand{\arraystretch}{1.05}
\fittabular{7}{l*{6}{c}}{%
\toprule
& \multicolumn{4}{c}{\textbf{PSNR (dB)}$\uparrow$} & \multicolumn{2}{c}{\textbf{Average}} \\
\cmidrule(lr){2-5}\cmidrule(lr){6-7}
\textbf{Methods} & Dir. & Spd. & Bul. & Avg. & SSIM$\uparrow$ & LPIPS$\downarrow$ \\
\midrule
ReCamMaster~\cite{BaiXFWMLCHBWZ2025} & 14.58 & 14.95 & 14.62 & 14.72 & 0.578 & 0.522 \\
TrajectoryCrafter~\cite{YuHXS2025} & 18.24 & 17.46 & 17.25 & 17.65 & 0.645 & 0.376 \\
FL4N~\cite{HongYASKSKKKHK2026} & 21.58 & 21.74 & 21.61 & 21.64 & 0.730 & 0.286 \\
SpaceTimePilot~\cite{HuangJCGWLH2026} & 22.46 & 21.47 & 22.15 & 22.03 & 0.755 & 0.228 \\
FL4N (posed)~\cite{HongYASKSKKKHK2026} & \cellcolor{ranksecond}23.65 & \cellcolor{ranksecond}23.81 & \cellcolor{ranksecond}23.52 & \cellcolor{ranksecond}23.66 & \cellcolor{ranksecond}0.772 & \cellcolor{ranksecond}0.190 \\
\textbf{\memor, flow} & 22.76 & 22.14 & 21.67 & 22.19 & 0.746 & \cellcolor{ranksecond}0.190 \\
\textbf{\memor, regression} & \cellcolor{rankfirst}25.95 & \cellcolor{rankfirst}25.14 & \cellcolor{rankfirst}24.53 & \cellcolor{rankfirst}25.21 & \cellcolor{rankfirst}0.809 & \cellcolor{rankfirst}0.166 \\
\bottomrule
}
\par\endgroup

%% file: sec/6_conclusion.tex
\begingroup
\interlinepenalty=10000
\section{Conclusion and Outlook}
\label{sec:conclusion}
Pose and geometry pretraining alone gives \memor one memory that, offline or online, yields state-of-the-art reconstruction.
Frozen, the same memory serves 4D tracking, 3D language grounding, navigation, and static plus dynamic novel view synthesis; each gains with pretraining scale.
Whether it can serve every spatial task remains open (\suppref{Limitations}).
A natural next step is to build VLMs on this memory rather than treat geometry as an add-on.\par
\endgroup

\section{Supplement}
\label{sec:supplement}
We highlight four questions from the 14 chapters of the \supppagelink{index.html}{interactive supplement} (\hyperref[sec:supplement-overview]{overview on p.~\pageref*{sec:supplement-overview}}).

\paragraph{What makes the memory transferable?}
We detail the training data and the five stages of pretraining, then isolate the effects of the architecture, supervision, and training recipe at fixed compute.
The \supppagelink{scaling-studies.html}{scaling studies} follow the same backbone through pretraining and show how each of the four downstream tasks improves as pose error falls.

\paragraph{When do more views help?}
The \supppagelink{benchmark-breakdowns.html}{interactive tables} let readers compare methods by dataset, number of views, and view selection.
We also test what changes when we shuffle the same images.
For \supppagelink{online-memory.html}{online reconstruction}, we show how memory grows with the sequence and how new views let \memor revise earlier camera estimates.

\paragraph{Which frame does the memory learn?}
In five \supppagelink{learned-world-frame.html}{interactive 3D examples}, readers can inspect where \memor places the origin, how its axes align with gravity, and whether reordering the images changes the coordinate frame.

\paragraph{What can we read from one memory?}
The four task chapters describe how we train and evaluate each decoder, including where the predictions fail.
The \projectlink{memory}{3D viewer} lets readers explore the airport in \cref{fig:teaser} from a single 34-second walk.
Follow the camera path, track three travelers, or find the sign that matches a description.

On the \href{\memorurl/index.html}{project page}, \projectlink{films}{videos of each task} show what changes when we query the same memory in different ways.
In \projectlink{grounding}{language grounding}, the phrase ``on my right'' picks out a different forklift when the viewer crosses the yard.
In \projectlink{views}{view synthesis}, we can move the camera while holding time fixed, or let the action unfold from a fixed viewpoint.

The \projectlink{quest}{Meta Quest~3 demo} brings grounding and navigation together: a visitor describes a room, and \memor locates it in 3D and plans a route there.
For a lighter take on the project, see \projectlink{memeor}{\emph{Memeor}}, a collection of three short films.

%% file: sec/supplement_overview.tex
\section*{Supplementary Material Overview}
\addcontentsline{toc}{section}{Supplementary Material Overview}
\label{sec:supplement-overview}
The \href{\suppbaseurl/index.html}{interactive supplement} contains the training recipes, controlled ablations, and per-dataset results.
Each \emph{Supplement} link in the paper opens the relevant chapter or subsection.

\subsection*{Technical Sections (A--N)}
\addcontentsline{toc}{subsection}{Technical Sections (A--N)}
\begin{description}[leftmargin=0.9em,labelsep=0.45em,itemsep=3.2pt,parsep=0pt,topsep=4pt]
\renewcommand{\crefpairconjunction}{\space\textcolor{memorrust}{and}\space}
\item[\hypertarget{supp:pretraining-recipe}{\supppagelink{pretraining-recipe.html}{A.\ Pretraining recipe}} (\cref{sec:pretraining,sec:training-scale}).]
Details the five context-growing training stages, pairwise log-normalized loss, covisibility view sampling, image and camera preprocessing, Muon and AdamW optimization, distributed training at scale, linear vs.\ DPT heads, and TDX progression after each stage.
\item[\hypertarget{supp:data-overview}{\supppagelink{data-overview.html}{B.\ Data overview}} (\cref{sec:pretraining}).]
Summarizes training corpus composition in scenes, unique images, and images seen, how single images and panoramas become multi-view sequences, and the distribution of sequence lengths.
\item[\hypertarget{supp:modeling-ablations}{\supppagelink{modeling-ablations.html}{C.\ Modeling ablations}} (\cref{sec:pretraining,sec:training-scale}).]
Presents fixed-budget ablations of scale separation, pose formulation and query sampling, sparse framewise supervision, post-hoc DPT fitting, shared KV projections, readout forcing, resolution, gated and sparse attention, and view sampling.
\item[\hypertarget{supp:architecture-comparisons}{\supppagelink{architecture-comparisons.html}{D.\ Architecture comparisons}} (\cref{sec:architecture-comparison}, \cref{tab:architecture}).]
Compares \memor against frame-wise geometry transformers at 1B parameters under equal data and compute, including the shared recipe, model details, and complete metrics behind \cref{tab:architecture}.
\item[\hypertarget{supp:scaling-studies}{\supppagelink{scaling-studies.html}{E.\ Scaling studies}} (\cref{fig:teaser}, \cref{sec:training-scale,sec:transfer}).]
Details four-task 1B transfer scaling (including view synthesis), equal-compute transfer against VGGT-$\Omega$, model and data power-law fits from 80M to 12B parameters, Stage~5 context scaling, and DINO initialization ablations.
\item[\hypertarget{supp:benchmark-breakdowns}{\supppagelink{benchmark-breakdowns.html}{F.\ Benchmark breakdowns}} (\cref{sec:reconstruction}, \cref{tab:tdx,tab:long-context}).]
Documents how TDX and the Long-context Benchmark are constructed and scored (including unregistered views and failed runs), provides interactive per-dataset, per-view-count, and per-objective tables, and evaluates robustness to shuffled view order.
\item[\hypertarget{supp:online-memory}{\supppagelink{online-memory.html}{G.\ Online memory}} (\cref{sec:memory,sec:reconstruction}, \cref{tab:online}).]
Reports rolling causal memory results on TDX and seven SLAM benchmarks, memory storage overhead, cached sparse inference, training throughput, online revision of past predictions, and memory growth.
\item[\hypertarget{supp:learned-world-frame}{\supppagelink{learned-world-frame.html}{H.\ Learned world frame}} (\cref{sec:pretraining}).]
Five interactive 3D examples show how \memor sets the origin, aligns its axes with gravity, and responds to reordered views.
\newpage
\item[\hypertarget{supp:tracking}{\supppagelink{tracking.html}{I.\ 4D tracking}} (\cref{sec:tracking}, \cref{tab:tracking}).]
Describes the frozen-memory 4D tracking decoder, training and evaluation protocol, per-dataset WorldTrack breakdowns, and online readout across chunk sizes.
\item[\hypertarget{supp:language-grounding}{\supppagelink{language-grounding.html}{J.\ 3D language grounding}} (\cref{sec:grounding}, \cref{tab:grounding}).]
Covers the grounding decoder architecture, 2D and 3D training stages, per-dataset OVSS and ScanRefer results, equal-terms baseline reruns, and grounding from arbitrary viewing cameras.
\item[\hypertarget{supp:robot-navigation}{\supppagelink{robot-navigation.html}{K.\ Robot navigation}} (\cref{sec:navigation}, \cref{tab:navigation}).]
Details the generative waypoint decoder, training recipe, metric scale conversion, TartanDrive~2.0 and PointBench protocols, per-distance and SPL breakdowns, and planning latency.
\item[\hypertarget{supp:view-synthesis}{\supppagelink{view-synthesis.html}{L.\ View synthesis}} (\cref{sec:view-synthesis}, \cref{tab:view-synthesis,tab:dynamic-view-synthesis}).]
Describes the regression and flow decoders, their training costs, and how they run online without retraining.
Compares 15 model configurations on TDX-Static-14 and tests how capture time affects synthesis on Cam$\times$Time.
\item[\hypertarget{supp:limitations}{\supppagelink{limitations.html}{M.\ Limitations}} (\cref{sec:conclusion}).]
Examines memory growth, loose grounding boxes, open-loop and RL navigation, trade-offs in view synthesis, data coverage, and failures on each task.
\item[\hypertarget{supp:extended-related-work}{\supppagelink{extended-related-work.html}{N.\ Extended related work}} (\cref{sec:related}).]
Expands the literature survey across memory decoding, feed-forward and generative view synthesis, streaming memory encoding, geometric pretraining, and spatial foundation models.
\end{description}

\subsection*{Videos and Interactive Demos}
\addcontentsline{toc}{subsection}{Videos and Interactive Demos}
\begin{itemize}[leftmargin=1.1em,itemsep=2.5pt,parsep=0pt,topsep=4pt]
\item \projectlink{memory}{\textbf{One airport walk.}} Follow three travelers, find a sign, and trace the route back to it in the 3D scene from \cref{fig:teaser}.
\item \projectlink{geometry}{\textbf{3D reconstruction.}} See how new views let \memor revise earlier camera poses.
\item \projectlink{tracking}{\textbf{4D tracking.}} Follow a skater's jump in 3D as the camera moves around the skater.
\item \projectlink{grounding}{\textbf{3D language grounding.}} Cross the yard and see which forklift is now ``on my right.''
\item \projectlink{views}{\textbf{View synthesis.}} Move the camera while time stands still, or watch the action from a fixed viewpoint.
\item \projectlink{navigation}{\textbf{Navigation.}} See how earlier views of an apartment help \memor avoid a wrong turn.
\item \projectlink{humanoids}{\textbf{Locomotion and object tracking.}} Watch a robot retrace its steps or track objects out of sight.
\item \projectlink{experiments}{\textbf{Interactive studies.}} Compare routes, vary camera motion and time, or inspect 3D Gaussian splats side by side.
\item \projectlink{quest}{\textbf{Meta Quest~3.}} Ask for ``the room with the projector screen'' and follow the route to it.
\item \projectlink{memeor}{\textbf{Memeor.}} Three shorts and a missing letter.
\end{itemize}

%% file: sec/contributions.tex
\pdfbookmark[1]{Author Contributions}{memor-contributions}%
\section*{Author Contributions}
\begingroup
\setlength{\parindent}{0pt}
\setlength{\parskip}{2pt}
\setlength{\emergencystretch}{1em}
\newcommand{\creditgroup}[2]{%
  \par\addvspace{5pt}\noindent
  \textsuperscript{#1}\,\textsc{#2}\enspace{\color{black!30}\hrulefill}\par\nobreak}
\newcommand{\credit}[1]{\mbox{\textbf{#1}}}

\creditgroup{\textasteriskcentered}{Co-leads}
\credit{Nikhil Keetha} and \credit{Yuchen Zhang} co-led \memor and designed the decoding interface that lets every task query the same scene memory.
Nikhil coordinated the project, designed the data pipeline and benchmarks, improved the training infrastructure and kernels, analyzed scaling, and wrote the paper.
Yuchen built the codebase, designed the memory transformer and its inference pipeline, optimized kernels and training, supported project coordination, and created figures.

\creditgroup{\textdagger}{Training, benchmarking \& data}
\credit{Johannes Schönberger} and \credit{Duncan Zauss} pretrained \memor on Meta's infrastructure.
Johannes built the benchmark suite, designed the view sampling methods, and advised the team on research priorities, model design, and training.
Duncan scaled the training infrastructure and ran ablations that informed our choice of data, architecture, and losses.
Duncan also worked on post-training for 3D Gaussian splatting, created the visualizations, and developed the \memor demos with Johannes and Saksham.
\credit{Manuel Lopez-Antequera} built the data ingestion and processing pipeline and implemented quality checks and per-sample logging.

\creditgroup{\textdaggerdbl}{Post-training}
\credit{Mehar Khurana} led post-training for novel view synthesis, \credit{Darshil Jariwala} for 3D language grounding, \credit{Minsik Jeon} for 4D tracking, and \credit{Saksham Sharma} for robot navigation.
Each led model and infrastructure development for their task, from data preparation and sampling to loss design and benchmarking.

\credit{Jay Karhade} helped design the 4D tracker and scaling experiments and worked on post-training for humanoid robots.
\credit{Omar Alama} co-designed the grounding model and its benchmarks.
\credit{Lorenzo Bertoni} scaled up view synthesis training, designed decoders, ran ablations, and analyzed the scaling curves.
\credit{Linfei Pan} and \mbox{Johannes} explored iterative refinement through looping.
Linfei also helped design benchmarks and prepare data.

\credit{Kevin Sheridan}, \credit{Khiem Vuong}, and \credit{Jensen Zhou} worked on data ingestion.
Kevin helped design post-training for confidence and gravity prediction, Khiem co-designed the view synthesis model, and Jensen advised on kernel and memory design.

\setlength{\parfillskip}{0pt plus .65\linewidth}
\creditgroup{\textsection}{Advising \& funding}
\credit{Christian Richardt}, \credit{Peter Hedman}, and \credit{Samuel Rota Bulò} advised the project.
Christian supported the data infrastructure and legal review.
\mbox{Peter Hedman} guided model design, experimentation, and analysis for novel view synthesis.
Samuel developed the pose formulation and improved the training losses.

Five advisors helped define the scope and goals of \memor.
\credit{Shubham Tulsiani} helped select experiments to test our hypotheses and critiqued the design of the memory and the pose and geometry decoders.
\credit{Sebastian Scherer} advised on robotics applications, efficiency, and testing.
\credit{Wenshan Wang} helped plan experiments and ablations and advised on memory design for SLAM and SfM.
\credit{Deva Ramanan} helped shape the paper narrative and guided the design of the memory and the decoders for pose, geometry, and view synthesis.
\credit{Peter Kontschieder} advised on experimental design and scaling analysis and provided guidance on the paper's narrative.
\par\endgroup

%% file: sec/acknowledgments.tex
\Needspace{30\baselineskip}
\section*{Acknowledgments}
\addcontentsline{toc}{section}{Acknowledgments}
\begingroup
\setlength{\parindent}{0pt}
\setlength{\parskip}{5pt}
\setlength{\emergencystretch}{1em}
\hyphenpenalty=10000
We thank Lorenzo Porzi, Ethan John Weber, and Norman Müller for their early involvement in \memor.

We thank Marc~Mapeke, Zaiwei~Zhang, Patrick~Labatut, Andrea~Vedaldi, Jianyuan~Wang, Rakesh~Ranjan, JQ~Huang, Adam~Harley, Zhao~Dong, Michael~Zollhöfer, and Rawal~Khirodkar for sharing their internal data with us.

We are grateful to the following folks for insightful discussions and feedback on the project:

\noindent\begin{minipage}[t]{.49\linewidth}
\raggedright\setlength{\baselineskip}{10.5pt}
Clara Cong\\
Kostas Derpanis\\
Bardienus Duisterhof\\
Johan Edstedt\\
James Emilian\\
Jakob Julian Engel\\
Tobias Fischer\\
Manu Gaur\\
Mateo Guaman Castro\\
Cherie Ho\\
Ayush Jain\\
Justin Johnson\\
Andrew Jong\\
Tarasha Khurana\\
Seungchan Kim\\
Arno Knapitsch\\
Xin Kong\\
Ryan Lu\\
Jonathon Luiten
\end{minipage}\hfill%
\begin{minipage}[t]{.49\linewidth}
\raggedright\setlength{\baselineskip}{10.5pt}
Ben Mildenhall\\
Dmytro Mishkin\\
David Nordstorm\\
Micah Nye\\
Luc Oth\\
Jay Patrikar\\
Samprithi Suresh Premalatha\\
Yuheng Qiu\\
Denis Rozumny\\
Ayush Saraf\\
Yawar Siddiqui\\
Matthew Sivaprakasam\\
Alan Song\\
Julian Straub\\
Jeff Tan\\
Yifan Wang\\
Gengshan Yang\\
Fan Zhang\\
Shibo Zhao
\end{minipage}\par\smallskip

We also thank the many friends in our research community who encouraged us to dream big and kept us going.

\section*{Funding and Computing Resources}
\addcontentsline{toc}{section}{Funding and Computing Resources}
Peter Kontschieder secured funding at Meta and Carnegie Mellon University (CMU), including computing resources at Meta.
Shubham~Tulsiani, Sebastian~Scherer, Wenshan~Wang, and Deva~Ramanan funded students at CMU.
Sebastian and Deva also supported CMU's computing infrastructure.

Meta RPS~74 funded this project.
At CMU, we used ABCI~3.0, provided by AIST and AIST Solutions, and hardware from an NVIDIA grant.
We also used \mbox{Bridges-2} at the Pittsburgh Supercomputing Center through allocation \texttt{cis220039p} from the Advanced Cyberinfrastructure Coordination Ecosystem: Services \& Support \mbox{(ACCESS) program}.
\par\endgroup

%% file: sec/7_llm_usage.tex
\section*{LLM Usage Statement}
\addcontentsline{toc}{section}{LLM Usage Statement}
\label{sec:llm-usage}

  \setlength{\parfillskip}{0pt plus .6\linewidth}
  \newcommand{\memorassistants}{Metamate (Meta), Codex (OpenAI), and Claude \mbox{(Anthropic)}}
We used \memorassistants{} as collaborative assistants during the development of this work, primarily for code development, debugging, and manuscript writing, including improvements to clarity, grammar, and presentation.
All research ideas, methodological decisions, experiments, analyses, and conclusions were directed and verified by the authors.
All AI-assisted outputs were reviewed and validated by the authors, who reviewed the content and correctness of this work.

%% file: references/supplement_citations.tex
\nocite{AlamaJBKWS2026,ChengSLWGV2026,DaoFERR2022,DauneHLWHYLGIPGC2024,DengTXYX2026,DuistZWLCR2025}
\nocite{ElBaRMKLRSGJJ2024,ElfleLAGLZO2026,ElfleZL2025,FangCZDZYL2026,GaoWFRCLCLYY2026,GoswaDLJ2026}
\nocite{HeinrRYLKTCM2025,HuXJFPKKXZFZOKASJBWSWKXB2023,HuYZCLCWYSS2024,HuangCWPZ2026,HuangWHLB2026,HuangWXH2025}
\nocite{HurHPHMZS2026,JatavKGOCMLISKTTMKPST2023,JinTLFSH2025,JinWZGBSH2026,KaraeRGNVR2024,KumarI2026}
\nocite{CharaLTS2024,ChenXZZPGCC2024,ChenYY2024,HongJSHYLK2025,HongYASKSKKKHK2026,ItkinIKCCB2026}
\nocite{JiangMXLRJXYPZLD2025,JinJTZBZLSX2025,KimRMS2026,LangKHW2026,SzymaCWRV2026,VanHWOSLTDZV2024}
\nocite{VeichHBP2026,WuVJNR2026,XuPWBBGP2025,YeLXLPYP2025,YuXYHLHGWST2026,ZhouGVVYBTRJ2025}
\nocite{LaiISV2026,LeeKY2026,LiZCCWZ2026,LinZZWZL2026,LiuL2026,LiuYZA2025}
\nocite{LuXHZZYSL2026,MuraiDD2025,OquabDMVSKFHMEABGHHLMRSSXJMLJB2024,PanSP2026,PatakSP2026,PatakSSP2025}
\nocite{QiZFWZ2026,RanziHKM2024,RaoCXHYTY2026,SIIRH2026,SariyWBMW2025,ShenDWCSLW2026}
\nocite{ShiZCWOCHYW2026,SimeoVSBOJKSYRMHWWDMSRVTBCMJLB2025,SridhSGL2024,SucarILV2026,TanSQAFZZXZSX2026,TeedD2021a}
\nocite{TriesSWWJS2022,WangHSNWT2026,WangKRN2024,WangTBXLSWXZ2024,WangTYCLSBLH2026,WangXDDXLSTY2025}
\nocite{WangXDXDTY2025,WeinzLLCABCACR2023,YangKHZXFZ2024,ZhangCWZWZG2026,ZhangCZXHMCYCHQXZ2025,ZhangLKWC2026}
\nocite{ZhangSWCLT2024,ZhangWXXRZSW2025,ZhuWZCZLCSPH2025,ZhuWZPL2025,ZiwenTZBLHFX2025}

\nocite{JainPGZSEFH2026,LeeCKKPS2025,ZhangSWPW2026,ZhaoZXCCLSW2026}

\nocite{ChenXZG2016,JordaJBYCNB2024,LoshcH2019,ZhaoGVLHXWSOSDBDNCHML2023}

\nocite{QiuWZHWYMYHHLZL2025}

\nocite{LiuXCFTTK2026}

\nocite{Shah2023GNM,NVIDIA2026Alpamayo15}

\nocite{FuTSCZDI2023,HongYASKSKKKHK2026,LangKHW2026,SzymaCWRV2026,ZhangIESW2018}
\nocite{MeschDLBSHLZDFTRK2026,SuvorLMRASKGPL2022,XuBGP2026}

\nocite{VGGTOmegaReproduction2026}

\nocite{BonneMK2026,CaoWCZHX2026,GaoZTLWL2026,HuangYYMML2026,JangJHCKKXL2026}
\nocite{VuongVR2026,WuWJYDKFC2026,XuQYGJXCP2026,YangWLXRP2026,ZhouLC2026}

\nocite{WuT2024,BadkiSWG2026,RajicXMLDGKPPT2025}